\documentclass[]{fairmeta}
\usepackage{horizonlab}
\usepackage{array}
\hypersetup{
    pdftitle={Looped Foundation Transformer for Video Geometry},
    pdfauthor={Zequn Chen, Zhengyu Zou, Xiangyu Sun, Liu Liu, Dingwen Zhang, Zhizhong Su}
}

\newcommand{\titlelogos}{%
  \raisebox{-0.5\height}{\includegraphics[width=1.5cm]{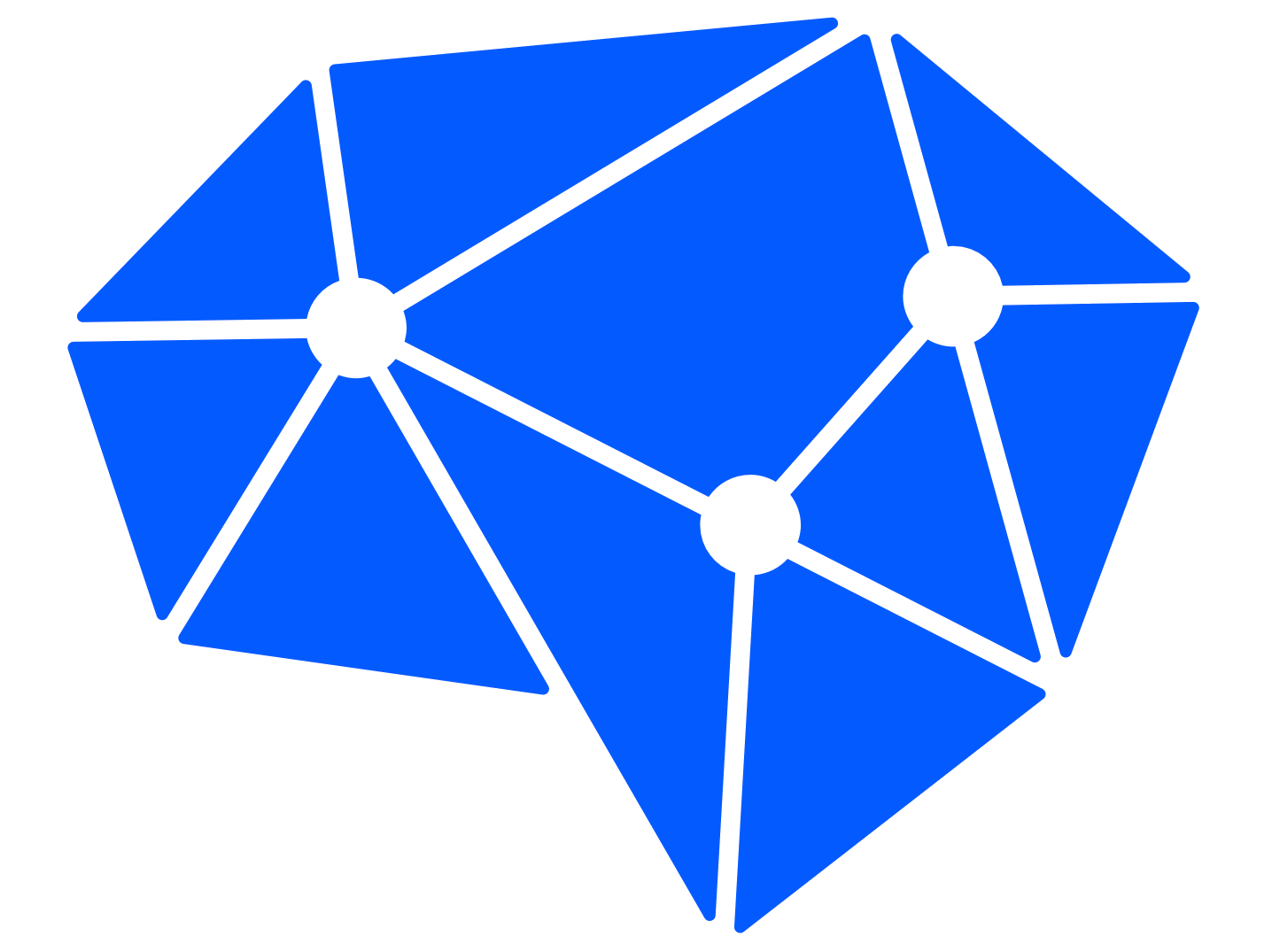}}%
  \hspace{0.35cm}%
  \raisebox{-0.5\height}{\includegraphics[height=0.92cm]{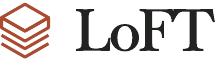}}%
}

\title{\calmfont{Looped Foundation Transformer for Video Geometry}}

\author[1,*]{\calmfont{Zequn Chen}}
\author[1,*]{\calmfont{Zhengyu Zou}}
\author[1,*]{\calmfont{Xiangyu Sun}}
\author[1]{\calmfont{Liu Liu}}
\author[2]{\calmfont{Dingwen Zhang}}
\author[1]{\calmfont{Zhizhong Su}}

\affiliation[1]{\calmfont{Horizon Robotics}}
\affiliation[2]{\calmfont{IAI, Hefei Comprehensive National Science Center}}

\contribution[*]{Equal contribution.}

\code{\url{https://github.com/HorizonRobotics/LoFT}}
\metadata[Model]{\url{https://huggingface.co/HorizonRobotics/LoFT}}
\webpage{\url{https://horizonrobotics.github.io/robot_lab/loft}\vspace{-12pt}}

\begin{document}

\abstract{
3D reconstruction has benefited from recent advances in architecture and training scale, yielding substantial gains in both accuracy and generalization. We focus on video reconstruction because a large proportion of real-world visual data, particularly data from dynamic scenes, takes the form of continuous video. We propose LoFT, a transformer with a two-loop architecture. The first loop aggregates visual features over progressively wider temporal windows, alternating these local steps with attention over the full clip to exploit the temporal continuity prior. The second loop predicts a camera pose and field of view for each frame and explicitly feeds the updated camera state back into the next feature update. Each loop reuses its own weights across iterations, allowing a single model to run at different refinement depths. We train LoFT on a mixture of 80 public dataset sources. At inference, LoFT adapts the initial window radius to the clip length. Compared with nine ranked baselines across SpatialBench Continuous, ClassicBench, and VRBench, LoFT achieves the best overall performance in both camera pose estimation and depth estimation.
}

\maketitle

\begin{figure}[!ht]
\centering
\includegraphics[width=\linewidth]{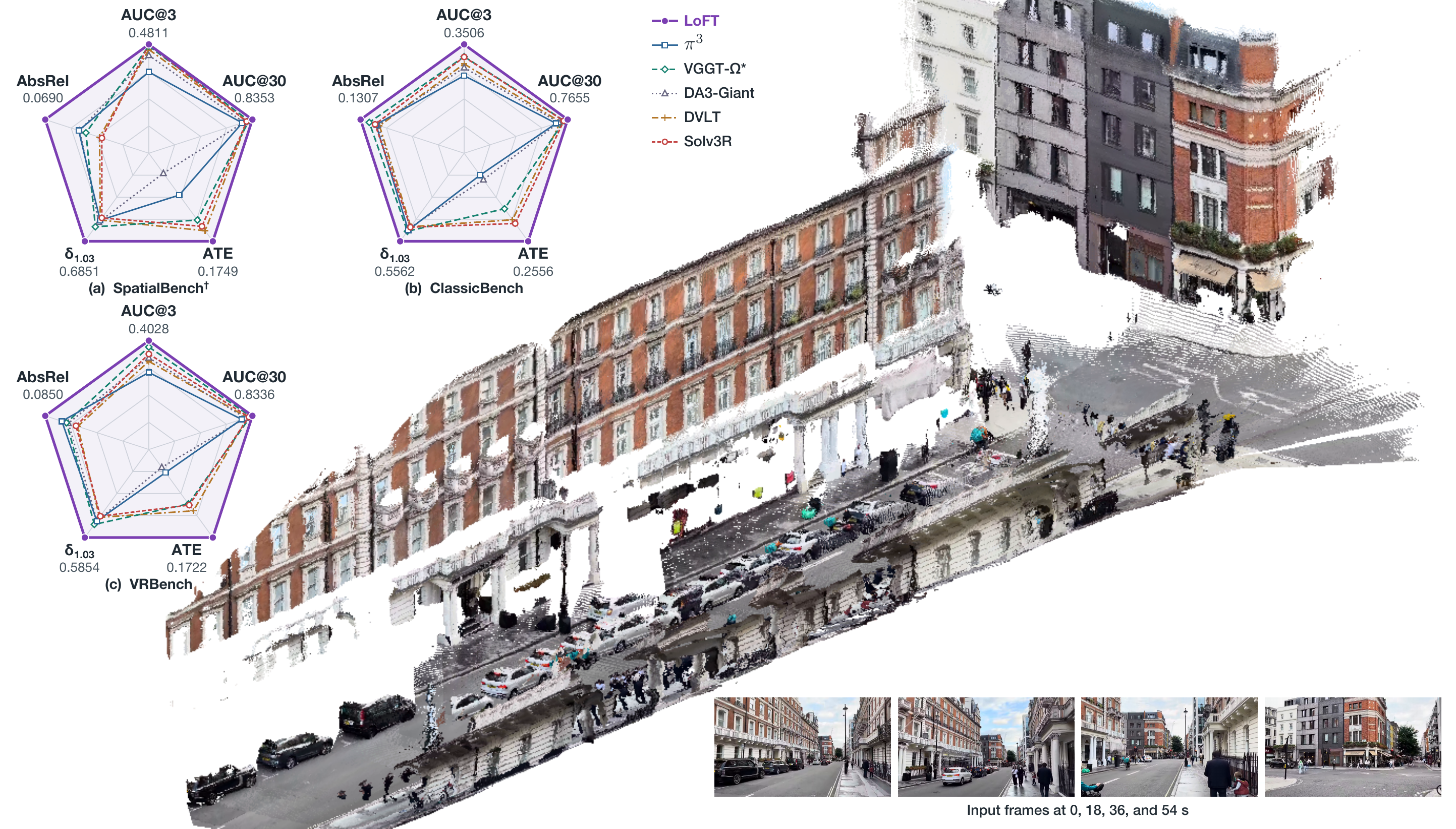}
\caption{\textbf{LoFT} reconstructs a street scene from RGB video (sampled frames at bottom right). The radar plots compare LoFT with five representative baselines, $\pi^3$~\cite{wang2026pi}, Retrained \mbox{VGGT-$\Omega$} \mbox{(VGGT-$\Omega^*$)}~\cite{wang2026vggt}, \mbox{DA3-Giant}~\cite{lin2025depth}, DVLT~\cite{burzio2026d}, and Solv3R~\cite{kwak2026solv3r}. SpatialBench$^\dagger$ denotes the continuous subset. Radii use $v/v_{\rm best}$ for AUC and $\delta_{1.03}$ and $v_{\rm best}/v$ for ATE and AbsRel, where $v_{\rm best}$ is the best plotted score (Tables~\ref{tab:spatialbench} and~\ref{tab:classicbench_vrbench}). Rings are spaced at $0.25$ intervals.}
\label{fig:teaser}
\end{figure}

\section{Introduction}
\label{sec:intro}

Geometry foundation models (GFMs)~\cite{lin2025depth,wang2026pi,wang2025vggt,wang2026vggt,10.1007/978-3-031-73220-1_5,burzio2026d,kwak2026solv3r} have advanced rapidly in recent years. These models take an end-to-end, data-driven approach to 3D reconstruction and are often more efficient at inference than traditional structure-from-motion (SfM) pipelines~\cite{Schonberger_2016_CVPR}. Recent studies have shown that GFM representations can improve spatial understanding in vision-language models~\cite{wu2026spatial,Fan_2026_CVPR} and robotic manipulation performance in vision-language-action (VLA) models~\cite{ICLR2026_d676c05a,wang2026vggt}, highlighting the potential of GFMs beyond reconstruction.

Existing GFMs~\cite{lin2025depth,wang2026pi,wang2025vggt,wang2026vggt,burzio2026d,kwak2026solv3r} often treat multiple images as a set and recover scene geometry by aggregating features across vision transformer layers and matching visual features across views. This formulation supports reconstruction from images presented in arbitrary order. When applied to video, however, it relies on visual features to establish correspondences across frames without explicitly using their temporal order. Video is a major source of real-world visual data and is more common than unordered collections of images of a scene. We therefore focus both our model design and our data processing on video reconstruction, without requiring the model to handle views in arbitrary order. To keep the model simple and flexible, we use local attention windows to incorporate information from neighboring frames without introducing complex explicit temporal modeling, such as temporal RoPE~\cite{wei2025videorope}.

Dynamic scene reconstruction is closely related to 3D point tracking, which estimates the trajectories of individual points in a scene. D4RT~\cite{Zhang_2026_CVPR} encodes a video into a scene representation. Given a source pixel, it predicts the corresponding point's 3D position at a target time in the coordinate system of a chosen camera. 4RC~\cite{luo20264rc} learns a shared video representation and conditions its decoder on a query frame and a target time to recover geometry and motion. $\pi^4$~\cite{wang2026pi4foundationmodel4d} uses two looped modules, one to reconstruct the scene and the other to track individual points in 3D.

Looped transformers~\cite{ICLR2024_b8402301,dehghani2019universaltransformers} update features by repeatedly applying a shared block. DVLT~\cite{burzio2026d} and Solv3R~\cite{kwak2026solv3r} use this design to refine multi-view reconstructions. Explicit geometric refinement is also common in both optimization-based and learning-based reconstruction methods. Bundle adjustment~\cite{10.1007/3-540-44480-7_21} jointly refines camera parameters and 3D points, while DROID-SLAM~\cite{NEURIPS2021_89fcd07f} iteratively updates camera poses and depth maps.

We combine these ideas in LoFT, a two-stage looped transformer for video reconstruction. The first loop alternates attention over progressively wider temporal windows with full-clip attention. The second jointly refines visual features and camera estimates. We supervise each camera prediction and re-encode the damped update to guide the next step.

Scaling up training data has shown promise across many domains, including visual geometry~\cite{wang2026vggt}. We assembled training data from $80$ publicly available sources of RGB images, depth maps, and camera parameters. We screened and cleaned the data to improve training stability and model performance. Neither training phase used internal or otherwise non-public data.

We evaluate LoFT on the continuous video subset of SpatialBench~\cite{peng2026spatialbench} and two benchmarks we curated for video reconstruction. ClassicBench combines seven established datasets. VRBench draws on 12 public and two self-collected datasets to cover robotics, autonomous driving, and general scenes. Across these benchmarks, LoFT performs best overall at estimating camera pose and depth.

\begingroup
\titlespacing*{\paragraph}{0pt}{0.6ex plus 0.2ex minus 0.1ex}{0.5em}
\section{Related Work}
\label{sec:related}

\paragraph{Geometry foundation models for 3D reconstruction.}
DUSt3R~\cite{10655144} predicts dense 3D point maps from a pair of uncalibrated images and aligns pairwise predictions into a common coordinate system.
Building on this pairwise formulation, MASt3R~\cite{10.1007/978-3-031-73220-1_5} introduces dense local descriptors to support image matching.
Moving beyond pairwise processing, VGGT~\cite{wang2025vggt} jointly processes multiple views and predicts camera parameters, depth maps, and 3D points from shared features.
Within this multi-view setting, $\pi^3$~\cite{wang2026pi} removes the need for a designated reference view through a permutation-equivariant architecture that predicts camera poses and local point maps.
Taking a different approach to geometric representation, Depth Anything 3~\cite{lin2025depth} represents scene geometry using depth maps and camera rays.
Complementing these architectural and representational advances, VGGT-$\Omega$~\cite{wang2026vggt} investigates how reconstruction accuracy scales with model size and training data.
Building on joint camera and depth prediction, LoFT further exploits the temporal order of input views to structure cross-frame attention, improving reconstruction quality on continuous video sequences.

\paragraph{Video reconstruction and 3D point tracking.}
CUT3R~\cite{wang2025continuous} maintains a scene state that is updated as each image arrives and predicts a dense point map for each view.
MoRe~\cite{fang2026moremotionawarefeedforward4d} uses grouped causal attention to aggregate observations over time and trains the model to distinguish dynamic motion from static scene structure.
D4RT~\cite{Zhang_2026_CVPR}, 4RC~\cite{luo20264rc}, and $\pi^4$~\cite{wang2026pi4foundationmodel4d} combine scene reconstruction with 3D point tracking.
In LoFT, neighboring frames exchange visual features within temporal windows, while full-clip attention connects more distant observations for camera and depth estimation.

\paragraph{Looped transformers and iterative geometric refinement.}
DVLT~\cite{burzio2026d} applies a shared transformer block repeatedly to multi-view features, allowing the number of refinement steps to vary at inference time.
Solv3R~\cite{kwak2026solv3r} learns an update operator that can continue refining an existing reconstruction and incorporate newly available views.
Explicit geometric estimates can also serve as the state of an iterative procedure.
Classical bundle adjustment~\cite{10.1007/3-540-44480-7_21} jointly refines camera parameters and 3D points by minimizing reprojection error.
DROID-SLAM~\cite{NEURIPS2021_89fcd07f} uses learned correspondence updates and a differentiable dense bundle adjustment layer to revise camera poses and pixelwise depths.
LoFT combines shared visual refinement with an explicit camera state.
At each step, the camera head predicts an absolute pose and field of view (FoV) for each frame.
The prediction receives direct supervision, and a damped update to the camera state is re-encoded to condition the next feature update.

\section{Method}
\label{sec:method}

\subsection{Problem Formulation}
\label{sec:problem_formulation}

Given an ordered RGB clip $\mathcal{I}=(I_1,\ldots,I_N)$ with $I_i\in\mathbb{R}^{H\times W\times 3}$, we estimate a camera pose $T_i$, intrinsics $K_i$, depth map $D_i$, and per-pixel depth confidence $C_i$ for each frame. A selected frame $r$ defines the reference coordinate system. We preserve the temporal order of the input when choosing $r$. We use world-to-camera poses. A pose $T_i=(R_i,\mathbf{t}_i)\in\mathrm{SE}(3)$ maps a point $\mathbf{X}$ from the reference system to camera coordinates $R_i\mathbf{X}+\mathbf{t}_i$. The pinhole intrinsic matrix $K_i$ has focal lengths $f_{i,x},f_{i,y}$ and a principal point at the image center. For a pixel $p=(u,v)$, $D_i(p)$ denotes depth along the optical axis. The corresponding 3D point in the reference coordinate system is
\begin{equation}
\mathbf{X}_i(p)=R_i^\top\!\left[D_i(p)K_i^{-1}\tilde{\mathbf{p}}-\mathbf{t}_i\right],
\quad \tilde{\mathbf{p}}=(u,v,1)^\top .
\end{equation}
Depths and translations share a single unknown scale per clip. We use $i,j$ for frame indices and $k$ for iterations of the camera refinement loop.

\subsection{Two-stage Looped Architecture}
\label{sec:looped_architecture}
\begin{figure}[!t]
    \centering
    \includegraphics[width=1.0\linewidth]{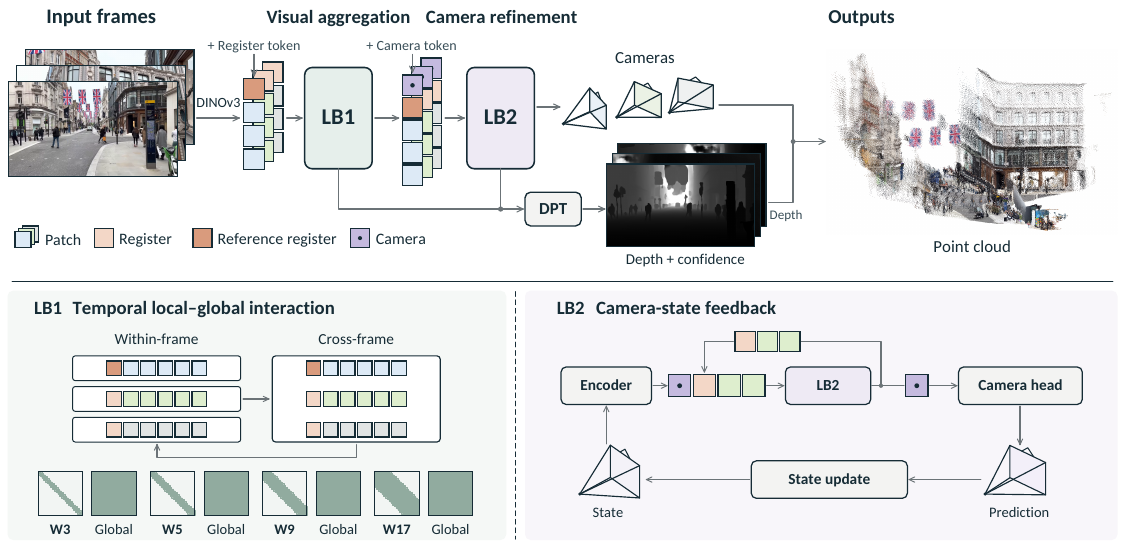}
    \caption{\textbf{LoFT for video geometry.} Loop Block 1 (LB1) alternates local and global attention. We show the phase-2 training window widths ($3,5,9,17$) with the first frame as reference. At inference, LoFT uses the middle frame and adapts the widths to clip length (Eq.~\eqref{eq:adaptive_a0}). Loop Block 2 (LB2) feeds damped pose and intrinsics updates into the next iteration. The DPT head~\cite{ranftl2021vision} predicts depth and confidence from features of both loops.}
    \label{fig:method}
\end{figure}

As shown in Fig.~\ref{fig:method}, we process the input clip with two loops in sequence: a visual aggregation loop (LB1) and a camera refinement loop (LB2). Each loop reuses its own pair of within-frame and cross-frame transformer blocks at every iteration, using hidden width 1024, 16 attention heads, and an MLP expansion factor of four, for a total of 514.5M parameters when counting shared weights once.

\paragraph{Visual aggregation.}
We initialize the image encoder from DINOv3 ViT-L/16~\cite{simeoni2025dinov3} and fine-tune it jointly with both loops to map each $I_i$ to patch tokens. LB1 prepends 16 learned register tokens to the patch tokens of each frame, using a distinct set of register embeddings for the reference frame $r$. It aggregates these visual features across iterations before introducing camera tokens. In the final model, LB1 alternates local and global cross-frame attention as described in Section~\ref{sec:temporal_interaction}.

\paragraph{Camera refinement.}
LB2 adds one camera token per frame to the visual tokens from LB1. Each iteration updates the tokens across all frames and reads a camera prediction from the updated features. Between iterations, the predicted cameras determine the camera tokens for the next step (Section~\ref{sec:camera_feedback}), and the final predictions give $(T_i,K_i)$.

A dense prediction transformer (DPT)~\cite{ranftl2021vision} reads features at the midpoint and end of each loop and decodes them once per frame: for output logits $z_i(p)$ and $c_i(p)$, it predicts depth $D_i(p)=\exp z_i(p)$ and confidence $C_i(p)=1+\exp c_i(p)$.

\subsection{Temporal Local--Global Interaction}
\label{sec:temporal_interaction}

Neighboring frames often observe overlapping surfaces, while frames farther apart can offer a wider baseline~\cite{fang2026moremotionawarefeedforward4d}. On its four local steps $\ell\in\{1,2,3,4\}$ (iterations $1,3,5,7$), LB1 expands its temporal windows by progressively doubling the temporal radius from a single integer initial radius $a_0\ge 1$: at local step $\ell$, queries from frame $i$ attend to all patch and register tokens in frames $j\in\{1,\ldots,N\}$ within radius $a_\ell=2^{\ell-1}a_0$, i.e., $|j-i|\le a_\ell$, giving window width
\begin{equation}
W_\ell = 2a_\ell + 1 .
\end{equation}
Phase-2 training on clips of up to $N_{\mathrm{train}}=64$ frames fixes $a_0=1$, giving radii $a_\ell\in\{1,2,4,8\}$ and widths $W_\ell\in\{3,5,9,17\}$ across the four local steps. Successive local steps thus compare observations across exponentially wider time offsets, and each is followed by a global step (iterations $2,4,6,8$) in which every frame can also draw on distant views, including revisits.

Let $M$ be the number of patch and register tokens per frame and $b=\min(a_\ell,N-1)$ the largest available offset at local step $\ell$. At offset $d>0$ there are $N-d$ frame pairs in each direction. Counting same-frame pairs as well, the number of cross-frame query--key pairs per head at a local step is $M^2\!\left[N+2\sum_{d=1}^{b}(N-d)\right]$, whereas a global step evaluates $N^2M^2$ pairs. When $N\le a_\ell+1$, every query attends to the entire clip ($N^2M^2$ pairs); for $N\ge a_\ell+1$ and fixed $a_0$, the local count grows linearly with $N$. Because LB1 shares weights across iterations, changing the window radius requires no change to the learned weights. At inference, LoFT adapts the initial radius to the clip length $N$ using
\begin{equation}
\label{eq:adaptive_a0}
a_0(N)=\operatorname{clamp}\!\left(
\left\lceil\log_2\!\left(\frac{2N}{N_{\mathrm{train}}}\right)\right\rceil,\,
1,\,a_{\max}\right),
\end{equation}
with $a_{\max}=5$. The radius stays at $1$ for $N\le64$ and increases by one as $N$ exceeds $64$, $128$, $256$, and $512$. Global steps in both loops retain quadratic dependence on clip length.

\subsection{Explicit Camera-state Feedback}
\label{sec:camera_feedback}

Let $k=1,\ldots,L$ index the refinement steps. We write $T_i^{(k)}$ for the pose predicted at step $k$ and $\bar T_i^{(k)}$ for the pose supplied to that step. We represent intrinsics by the vertical and horizontal fields of view (FoV) $\boldsymbol{\phi}=(\phi_y,\phi_x)$ in radians. These define $f_y=H/[2\tan(\phi_y/2)]$ and $f_x=W/[2\tan(\phi_x/2)]$. For RGB-only inference, each frame starts from $\bar T_i^{(1)}=\mathbf{I}_4$ and $\bar{\boldsymbol{\phi}}_i^{(1)}=(\pi/3,\pi/3)$.

\paragraph{Readout.}
We describe each incoming camera by a nine-dimensional vector comprising its translation, rotation quaternion, and two fields of view. A camera encoder maps these vectors to width 1024 and applies two attention blocks across frames to produce one token per camera. After the refinement block updates the tokens, a shared camera head concatenates the within-frame and cross-frame features of the camera and register tokens, applies two blocks at width 2048, and reads an absolute pose $T_i^{(k)}$ and fields of view $\boldsymbol{\phi}_i^{(k)}$, which determine $K_i^{(k)}$.

\paragraph{Feedback.}
For $k<L$, we update the pose by moving a fraction $\alpha_k$ of the way toward the prediction in $\mathrm{SE}(3)$. We use the same coefficient for both fields of view in log space,
\begin{equation}
\begin{aligned}
\Delta_i^{(k)}
 &= \operatorname{Log}\!\left(T_i^{(k)}[\bar T_i^{(k)}]^{-1}\right),\\
\bar T_i^{(k+1)}
 &= \operatorname{Exp}\!\left(\alpha_k\Delta_i^{(k)}\right)\bar T_i^{(k)},\\
\log\bar{\boldsymbol{\phi}}_i^{(k+1)}
 &= (1-\alpha_k)\log\bar{\boldsymbol{\phi}}_i^{(k)}
    +\alpha_k\log\tilde{\boldsymbol{\phi}}_i^{(k)} .
\end{aligned}
\end{equation}
Here $\operatorname{Log}$ and $\operatorname{Exp}$ are the Lie group maps. The field-of-view logarithm acts componentwise, and $\tilde{\boldsymbol{\phi}}_i^{(k)}$ contains the predicted angles clipped to $[\epsilon,\pi-\epsilon]$ for feedback, with $\epsilon=10^{-4}$. Across the $L-1$ updates, $\alpha_k$ increases linearly from $0.5$ to $0.8$. The encoder converts the updated states to fresh camera tokens. The visual and register tokens carry forward from the previous step.

During training, gradients pass through the recurrent visual features and the camera encoder. We detach the camera values used to construct the feedback state and directly supervise the head prediction at each step. At $k=L$, the head output $(T_i^{(L)},K_i^{(L)})$ is the reported camera for frame $i$.

\newpage
\subsection{Training}
\label{sec:training}

\begin{table}[htbp]
\centering
\caption{\textbf{Training settings by phase.} $a_0$ is the initial window radius in LB1.}
\label{tab:loft_impl_settings}
\small
\renewcommand{\arraystretch}{1.15}
\begin{tabular}{@{}lcc@{}}
\toprule
\textbf{Setting} & \textbf{Phase 1} & \textbf{Phase 2} \\
\midrule
Training sources & 42 & 80 \\
NVIDIA B300 GPUs & 32 & 48 \\
Update steps & 100,000 & 150,000 \\
Frames per clip $N$ & $1$--$32$ & $1$--$64$ \\
Aspect ratio $H/W$ & $0.33$--$1.33$ & $0.30$--$1.50$ \\
LB1 iterations & $8$ & $8$ \\
LB2 iterations $L$ & $8$ & $\{6,8,10\}$ \\
LB1 local schedule & All global & $a_0 = 1$ \\
Training reference $r$ & First frame & Uniform over clip \\
Peak LR, image encoder & $2\times10^{-5}$ & $2\times10^{-6}$ \\
Peak LR, other weights & $2\times10^{-4}$ & $2\times10^{-5}$ \\
Camera weights $(\lambda_s,\rho_s)$ & $(3,0)$ & $(5,0.5)$ \\
Dense loss percentile & 98th & 99th \\
\bottomrule
\end{tabular}
\end{table}

\paragraph{Training data.}
We train on approximately 2.97M sequences (961.8M images) from 80 public sources spanning indoor and outdoor scenes, driving, manipulation, egocentric video, and object-centric reconstruction. Phase~1 uses 42 sources and phase~2 uses all 80 (Table~\ref{tab:training_datasets}). We use only designated training splits where available. Appendix~\ref{sec:app_dataset_details} details sampling and preprocessing.

\paragraph{Training schedule and optimization.}
In both phases (Table~\ref{tab:loft_impl_settings}), we use AdamW ($\beta_1=0.9$, $\beta_2=0.95$, weight decay $0.05$, global gradient norm clip $1.0$), bfloat16 mixed precision, and hybrid-sharded data parallelism. A 5\% linear warmup precedes cosine learning-rate decay.
In \textbf{phase~1}, both loops use global cross-frame attention with $r=1$ and canonical camera initialization.
In \textbf{phase~2}, we enable local--global attention in LB1, sample $L$ uniformly from $\{6,8,10\}$, and choose $r$ uniformly within the clip.

For each phase-2 clip, we use canonical initialization ($90\%$), hold ground-truth cameras fixed throughout LB2 ($5\%$), or refine perturbed ground-truth cameras ($5\%$). Perturbations include $5^\circ$ rotation-vector noise per axis on non-reference views, $0.02$ normalized scene units of Gaussian center noise, and log-normal focal scaling $\exp(\eta)$ with $\eta\sim\mathcal{N}(0,0.05^2)$. Camera targets remain clean.

\paragraph{Camera supervision.}
We supervise each camera prediction and the final depth and 3D point maps using
\begin{equation}
\label{eq:total_loss}
\begin{aligned}
\mathcal L_s
 &= \lambda_s\sum_{k=1}^L w_k
       \bigl(\ell_{\rm abs}^{(k)}+\rho_s\ell_{\rm rel}^{(k)}\bigr)
       +\mathcal L_D+\,\mathcal L_X,\\
w_k &= \frac{0.7^{L-k}}{\sum_{h=1}^L 0.7^{L-h}} ,
\end{aligned}
\end{equation}
with weights $(\lambda_s,\rho_s)$ for phase $s\in\{1,2\}$ from Table~\ref{tab:loft_impl_settings}. We compute camera losses on raw predictions before damping, only for clips with valid camera targets. The absolute loss $\ell_{\rm abs}^{(k)}$ sums component-wise $L_1$ errors on translation, rotation quaternion, and FoV with weights $1.0$, $1.0$, and $0.5$. In phase~2, the relative loss $\ell_{\rm rel}^{(k)}$ averages over frame pairs $i<j$ excluding pairs containing $r$ or with near-identical ground-truth poses (both relative translation norm and rotation angle $\le 10^{-6}$). For each retained pair, it compares $T_i^{(k)}[T_j^{(k)}]^{-1}$ against ground truth via a smooth-$L_1$ translation error (transition $0.1$, weight $1.0$) plus the geodesic rotation angle (weight $0.2$). The relative loss is zero for clips with no eligible pairs, including those with $N<3$.

\smallskip
\begin{samepage}
\paragraph{Dense supervision.}
In Eq.~\eqref{eq:total_loss}, $\mathcal L_D$ has weight $1.0$ and $\mathcal L_X$ incorporates a $0.5$ factor. For each valid pixel, the depth residual is the absolute error in $D_i(p)$, and the point residual is the Euclidean distance between the target point and $\mathbf{X}_i(p)$ back-projected with the final \emph{predicted} pose and intrinsics (using ground-truth intrinsics only during the first 5\% warmup of phase~1). This point loss couples depth and camera estimates even when conditioning on ground-truth cameras. For each residual $e$, $\mathcal L_D$ or $\mathcal L_X$ sums the mean of $e$ and the mean of $C_i(p)e-0.2\log C_i(p)$, filtered separately at the 98th percentile in phase~1 and the 99th in phase~2. Synthetic clips additionally include multiscale gradient supervision with weight $0.1$ inside $\mathcal L_D$ (and surface-normal supervision inside $\mathcal L_X$ in phase~1).\par
\end{samepage}

On clips with valid 3D targets, we normalize predictions and targets separately by the mean distance of valid 3D points from the reference origin under the ground-truth validity mask. On the prediction side, one scale per clip from the final point map normalizes predicted depths and all camera readout translations in the loss, while recurrent camera states retain their forward-pass scale.

\section{Experiments}
\label{sec:experiments}

\subsection{Experimental Setup}
\label{sec:experimental_setup}

\paragraph{Benchmarks.}
We report results on three benchmarks and their deduplicated union (\textbf{Pooled}). Appendix~\ref{sec:app_benchmark_details} details the datasets and sampling protocols.
\textbf{SpatialBench Continuous} comprises the 98 continuous videos in SpatialBench Medium~\cite{peng2026spatialbench}, excluding 31 discontinuous sets.
\textbf{ClassicBench} combines 169 sequences from seven established datasets.
\textbf{VRBench} (Video Reconstruction Benchmark) contains 207 sequences from 12 public and two self-collected datasets \mbox{($N\in[20,200]$)}. For long-horizon analysis, \textbf{extended VRBench} covers 186 recordings of up to 1,000 frames each. For sources shared with training, we use held-out splits.

\paragraph{LoFT inference.} We evaluate a single final LoFT checkpoint on all three benchmarks and Pooled. RGB-only inference uses canonical camera initialization, the middle frame as reference, $8+8$ iterations, and the adaptive radius $a_0(N)$ in Eq.~\eqref{eq:adaptive_a0}. We conduct ablation and efficiency studies independently and may use separate checkpoints.

\paragraph{Baselines.}
We evaluate MapAnything~\cite{keetha2026mapanything}, VGGT~\cite{wang2025vggt}, 4RC~\cite{luo20264rc}, $\pi^3$~\cite{wang2026pi}, $\pi^4$~\cite{wang2026pi4foundationmodel4d}, DA3-Giant~\cite{lin2025depth}, DVLT~\cite{burzio2026d}, Solv3R~\cite{kwak2026solv3r}, and the public ($512$\,px) and retrained ($416$\,px) \mbox{VGGT-$\Omega$}~\cite{wang2026vggt} checkpoints.

The VGGT-$\Omega$ authors flag potential training-data contamination in the public checkpoint. We follow their recommendation and rank only the retrained version. We preserve input order and use the middle frame for models that support a reference view. Neither $\pi^3$ nor $\pi^4$ uses a reference frame at inference. DVLT and Solv3R run 16 iterations.

\paragraph{Evaluation protocol and metrics.}
Following SpatialBench~\cite{peng2026spatialbench}, we use each model's input resolution and patch size (Appendix~\ref{sec:benchmark_evaluation_setup}). For \textbf{depth}, we fit a per-sequence median-ratio scale on valid ground-truth pixels and compute AbsRel and RMSE ($\downarrow$), along with threshold accuracies $\delta_t$ for $t\in\{1.03,1.10,1.25\}$ ($\uparrow$).

For \textbf{camera pose}, we evaluate all methods in the coordinate system of the middle frame. Each pair $i<j$ yields $e_{ij}=\max(e^R_{ij},e^t_{ij})$ from relative rotation error $e^R_{ij}$ and unsigned translation-direction error $e^t_{ij}=\min(\theta_{ij},180^\circ-\theta_{ij})$ in degrees ($\epsilon=10^{-15}$-stabilized normalization gives $90^\circ$ at zero translation); AUC@$K$ ($K\in\{3,5,15,30\}$, $\uparrow$) integrates the sequence's pair-error CDF over $1^\circ$ bins up to $K^\circ$.

For \textbf{trajectory}, after Umeyama $\mathrm{Sim}(3)$ alignment~\cite{umeyama1991least}, we compute camera-center RMSE as ATE and adjacent-frame ($\Delta=1$) mean relative translation and rotation errors as $\mathrm{RPE}_t$ (ground-truth units; meters on metric datasets) and $\mathrm{RPE}_r$ (degrees, $\downarrow$). Metrics are computed per sequence and averaged equally.

\newpage
\begin{table}[!t]
\centering
\caption{\textbf{Reconstruction on SpatialBench Continuous and ClassicBench.} Gray rows are unranked. The best and second-best scores are \textbf{bold} and \underline{underlined}, respectively.}
\label{tab:spatialbench}
\small
\setlength{\tabcolsep}{3pt}
\renewcommand{\arraystretch}{1.32}
\resizebox{\linewidth}{!}{%
\begin{tabular}{@{}l*{10}{w{c}{4.5em}}@{}}
\toprule
\multirow{2}{*}{\textbf{Method}} & \multicolumn{5}{c}{\textbf{SpatialBench Continuous}} & \multicolumn{5}{c}{\textbf{ClassicBench}} \\
\cmidrule(lr){2-6}\cmidrule(lr){7-11}
& AbsRel $\downarrow$ & $\delta_{1.03}\uparrow$ & AUC@3 $\uparrow$ & AUC@30 $\uparrow$ & ATE $\downarrow$ & AbsRel $\downarrow$ & $\delta_{1.03}\uparrow$ & AUC@3 $\uparrow$ & AUC@30 $\uparrow$ & ATE $\downarrow$ \\
\midrule
MapAnything~\cite{keetha2026mapanything} & 0.1772 & 0.2854 & 0.1710 & 0.5808 & 1.8061 & 0.1739 & 0.3522 & 0.1171 & 0.5539 & 3.7913 \\
VGGT~\cite{wang2025vggt} & 0.1552 & 0.4617 & 0.3776 & 0.6806 & 0.4108 & 0.1713 & 0.3770 & 0.2300 & 0.6599 & 0.9471 \\
4RC~\cite{luo20264rc} & 0.1073 & 0.5494 & 0.3696 & 0.7207 & 0.8225 & 0.1852 & 0.4532 & 0.2706 & 0.7004 & 1.3776 \\
$\pi^3$~\cite{wang2026pi} & 0.1019 & 0.5217 & 0.3591 & 0.7538 & 0.3680 & 0.1536 & 0.4856 & 0.2499 & 0.6795 & 1.0273 \\
DA3-Giant~\cite{lin2025depth} & 0.1033 & 0.5359 & 0.4328 & 0.7670 & 0.7690 & 0.1566 & 0.4690 & 0.2758 & 0.6999 & 0.8492 \\
DVLT~\cite{burzio2026d} & 0.1452 & 0.5200 & 0.4587 & 0.7930 & 0.1987 & 0.1599 & 0.4638 & 0.2877 & 0.7123 & 0.3381 \\
Solv3R~\cite{kwak2026solv3r} & 0.1523 & 0.5031 & \underline{0.4798} & 0.7890 & 0.2106 & 0.1520 & 0.4671 & 0.3100 & 0.7368 & \underline{0.3203} \\
Retrained VGGT-$\Omega$~\cite{wang2026vggt} & 0.1136 & 0.5722 & 0.4738 & 0.8079 & 0.2305 & 0.1427 & 0.4930 & \underline{0.3112} & \underline{0.7397} & 0.4052 \\
\textcolor{black!50}{Public VGGT-$\Omega$~\cite{wang2026vggt}} & \textcolor{black!50}{0.0779} & \textcolor{black!50}{0.5802} & \textcolor{black!50}{0.4552} & \textcolor{black!50}{0.8001} & \textcolor{black!50}{0.2291} & \textcolor{black!50}{0.0910} & \textcolor{black!50}{0.6231} & \textcolor{black!50}{0.3576} & \textcolor{black!50}{0.7758} & \textcolor{black!50}{0.3066} \\
$\pi^4$~\cite{wang2026pi4foundationmodel4d} & \underline{0.0715} & \underline{0.5983} & 0.4695 & \underline{0.8259} & \textbf{0.1632} & \underline{0.1336} & \underline{0.5035} & 0.2896 & 0.7209 & 0.7848 \\
\midrule
\textcolor{black!50}{LoFT (fixed $a_0=1$)} & \textcolor{black!50}{0.0693} & \textcolor{black!50}{0.6819} & \textcolor{black!50}{0.4790} & \textcolor{black!50}{0.8344} & \textcolor{black!50}{0.1721} & \textcolor{black!50}{0.1307} & \textcolor{black!50}{0.5559} & \textcolor{black!50}{0.3472} & \textcolor{black!50}{0.7640} & \textcolor{black!50}{0.4549} \\
\textbf{LoFT} & \textbf{0.0690} & \textbf{0.6851} & \textbf{0.4811} & \textbf{0.8353} & \underline{0.1749} & \textbf{0.1307} & \textbf{0.5562} & \textbf{0.3506} & \textbf{0.7655} & \textbf{0.2556} \\
\bottomrule
\end{tabular}%
}
\end{table}

\begin{table}[!t]
\centering
\caption{\textbf{Reconstruction on VRBench and Pooled} (357 unique sequences). Notation follows Table~\ref{tab:spatialbench}.}
\label{tab:classicbench_vrbench}
\small
\setlength{\tabcolsep}{3pt}
\renewcommand{\arraystretch}{1.32}
\resizebox{\linewidth}{!}{%
\begin{tabular}{@{}l*{10}{w{c}{4.5em}}@{}}
\toprule
\multirow{2}{*}{\textbf{Method}} & \multicolumn{5}{c}{\textbf{VRBench}} & \multicolumn{5}{c}{\textbf{Pooled}} \\
\cmidrule(lr){2-6}\cmidrule(lr){7-11}
& AbsRel $\downarrow$ & $\delta_{1.03}\uparrow$ & AUC@3 $\uparrow$ & AUC@30 $\uparrow$ & ATE $\downarrow$ & AbsRel $\downarrow$ & $\delta_{1.03}\uparrow$ & AUC@3 $\uparrow$ & AUC@30 $\uparrow$ & ATE $\downarrow$ \\
\midrule
MapAnything~\cite{keetha2026mapanything} & 0.1421 & 0.3231 & 0.1141 & 0.5859 & 1.9336 & 0.1600 & 0.3301 & 0.1445 & 0.6046 & 2.5384 \\
VGGT~\cite{wang2025vggt} & 0.1406 & 0.3848 & 0.2317 & 0.6970 & 0.7321 & 0.1511 & 0.4241 & 0.2954 & 0.7051 & 0.7542 \\
4RC~\cite{luo20264rc} & 0.1157 & 0.4972 & 0.3546 & 0.7719 & 1.1361 & 0.1414 & 0.5052 & 0.3627 & 0.7572 & 1.2170 \\
$\pi^3$~\cite{wang2026pi} & 0.1012 & 0.4759 & 0.2851 & 0.7471 & 0.6573 & 0.1207 & 0.4993 & 0.3223 & 0.7450 & 0.7154 \\
DA3-Giant~\cite{lin2025depth} & 0.1093 & 0.4741 & 0.3393 & 0.7775 & 0.8503 & 0.1247 & 0.5006 & 0.3719 & 0.7670 & 0.8874 \\
DVLT~\cite{burzio2026d} & 0.1238 & 0.4514 & 0.3263 & 0.7936 & \underline{0.2472} & 0.1399 & 0.4853 & 0.3760 & 0.7818 & \underline{0.2788} \\
Solv3R~\cite{kwak2026solv3r} & 0.1208 & 0.4435 & 0.3534 & 0.8055 & 0.2726 & 0.1370 & 0.4786 & 0.3988 & 0.7925 & 0.2932 \\
Retrained VGGT-$\Omega$~\cite{wang2026vggt} & 0.1069 & 0.4980 & 0.3793 & \underline{0.8202} & 0.2786 & 0.1210 & 0.5153 & \underline{0.4064} & \underline{0.8020} & 0.3344 \\
\textcolor{black!50}{Public VGGT-$\Omega$~\cite{wang2026vggt}} & \textcolor{black!50}{0.0844} & \textcolor{black!50}{0.5337} & \textcolor{black!50}{0.3518} & \textcolor{black!50}{0.8093} & \textcolor{black!50}{0.2849} & \textcolor{black!50}{0.0904} & \textcolor{black!50}{0.5775} & \textcolor{black!50}{0.4013} & \textcolor{black!50}{0.8100} & \textcolor{black!50}{0.2960} \\
$\pi^4$~\cite{wang2026pi4foundationmodel4d} & \textbf{0.0795} & \underline{0.5287} & \underline{0.3797} & 0.8041 & 0.4064 & \textbf{0.1013} & \underline{0.5415} & 0.4018 & 0.7955 & 0.4894 \\
\midrule
\textcolor{black!50}{LoFT (fixed $a_0=1$)} & \textcolor{black!50}{0.0851} & \textcolor{black!50}{0.5835} & \textcolor{black!50}{0.3993} & \textcolor{black!50}{0.8320} & \textcolor{black!50}{0.2627} & \textcolor{black!50}{0.1031} & \textcolor{black!50}{0.5903} & \textcolor{black!50}{0.4299} & \textcolor{black!50}{0.8201} & \textcolor{black!50}{0.3122} \\
\textbf{LoFT} & \underline{0.0850} & \textbf{0.5854} & \textbf{0.4028} & \textbf{0.8336} & \textbf{0.1722} & \underline{0.1029} & \textbf{0.5922} & \textbf{0.4337} & \textbf{0.8216} & \textbf{0.2120} \\
\bottomrule
\end{tabular}%
}
\end{table}

\subsection{Main Reconstruction Results}
\label{subsec:reconstruction_results}

\paragraph{Quantitative comparisons.}
Across the three benchmarks, LoFT performs best overall in camera pose and depth estimation (Tables~\ref{tab:spatialbench} and~\ref{tab:classicbench_vrbench}). It achieves the highest AUC@3 and AUC@30 on each benchmark and on Pooled, with the largest margins on ClassicBench. Compared with the best ranked baseline for each metric and benchmark, LoFT reduces ATE by $20.2\%$ on ClassicBench and $30.3\%$ on VRBench. For depth, the relative gain in $\delta_{1.03}$ ranges from $10.5\%$ on ClassicBench to $14.5\%$ on SpatialBench Continuous, where the score rises from $0.5983$ to $0.6851$.

\paragraph{Qualitative comparisons.}
Figures~\ref{fig:experiment_scene} and~\ref{fig:experiment_comparison} show reconstructions and comparisons with Public VGGT-$\Omega$. Appendix~\ref{sec:app_extra_vis} includes single-pass reconstructions of 900-frame videos.

\begin{figure}[p]
    \centering
    \includegraphics[width=0.42\linewidth]{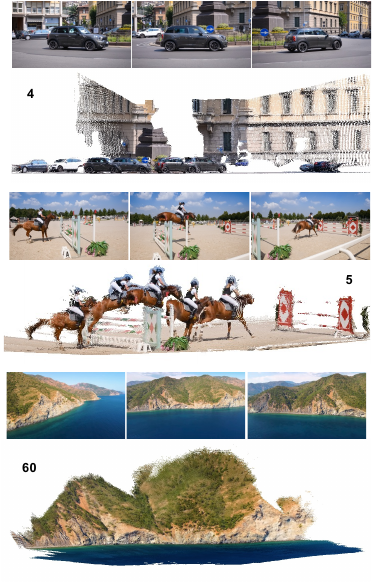}
    \caption{\textbf{LoFT reconstructions of static and dynamic scenes} from 4, 5, and 60 input frames.}
    \label{fig:experiment_scene}
\end{figure}

\begin{figure}[p]
    \centering
    \includegraphics[width=0.82\linewidth]{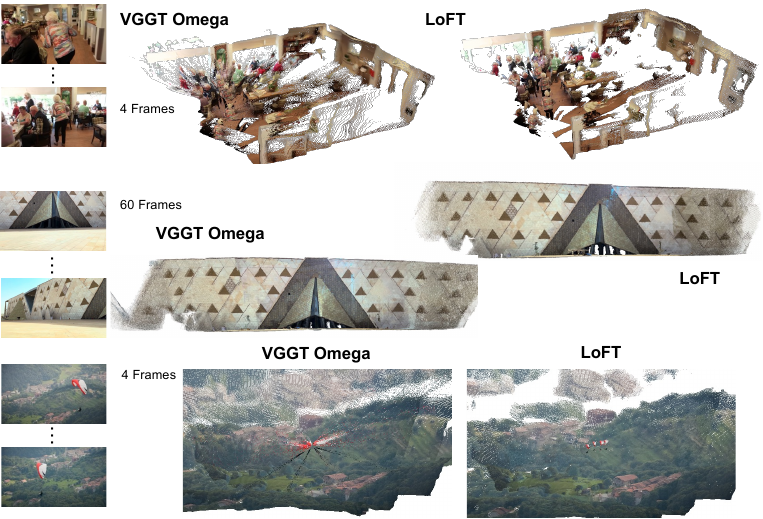}
    \caption{\textbf{In-the-wild reconstructions} by LoFT and Public VGGT-$\Omega$~\cite{wang2026vggt}.}
    \label{fig:experiment_comparison}
\end{figure}

\clearpage
\subsection{Ablation Studies and Analysis}
\label{subsec:ablations}

\begin{table}[!ht]
\centering
\caption{\textbf{Ablations on SpatialBench Medium (all 129 sequences).} We retrained VGGT-$\Omega$ under the same conditions as the LoFT variants, using a DINOv3-initialized encoder and 100K training steps on the 42 phase-1 sources (Table~\ref{tab:training_datasets}). LoFT base uses $8+8$ global attention steps, canonical camera initialization, $r=1$, and per-step camera supervision with damped feedback. Each indented row adds one component to this base. We use $\delta_{1.25}$ for these shorter training runs.}
\label{tab:ablation}
\renewcommand{\arraystretch}{1.16}
\setlength{\tabcolsep}{7pt}
\begin{adjustbox}{max width=\linewidth}
\begin{tabular}{@{}lccccc@{}}
\toprule
Model & AbsRel$\downarrow$ & $\delta_{1.25}\uparrow$
      & AUC@3$\uparrow$ & AUC@30$\uparrow$ & ATE$\downarrow$ \\
\midrule
VGGT-$\Omega$~\cite{wang2026vggt}
      & 0.1051 & 0.8830 & 0.0876 & 0.5374 & 3.1524 \\
\midrule
LoFT (final-step supervision)
      & 0.1093 & 0.8804 & 0.1082 & 0.6104 & 2.8038 \\
LoFT base
      & 0.0864 & \textbf{0.9171} & 0.1533 & 0.6463 & 2.6600 \\
\quad + cam.\ aug.
      & 0.0915 & 0.9113 & 0.1662 & 0.6565 & 2.7725 \\
\quad + loop-depth sampling
      & 0.0928 & 0.9105 & 0.1739 & 0.6590 & \textbf{2.2125} \\
\quad + local--global attention
      & 0.0871 & 0.9116 & 0.1789 & 0.6734 & 3.4675 \\
LoFT (all three)
      & \textbf{0.0860} & 0.9126 & \textbf{0.2313} & \textbf{0.7056} & 2.8328 \\
\bottomrule
\end{tabular}
\end{adjustbox}
\end{table}

\paragraph{Explicit camera feedback and training components.}
In Table~\ref{tab:ablation}, \emph{LoFT (final-step supervision)} propagates camera tokens through LB2 without explicit feedback and supervises only the last prediction. Adding per-step supervision and damped $\mathrm{SE}(3)$/FoV feedback (\emph{LoFT base}) improves depth, camera pose, and trajectory estimates.

Each phase-2 component improves camera pose estimation when added individually. Local--global attention gives the largest gain in pose accuracy, while loop-depth sampling yields the lowest trajectory error. Combining the three components improves pose accuracy further, though trajectory error is higher than with loop-depth sampling alone.

\paragraph{Initial window radius $a_0$ and adaptive inference.}
\label{subsec:window_analysis}
We vary $a_0$ while holding frames and weights fixed within each comparison (Table~\ref{tab:app_loft_window_mechanism} and Appendix~\ref{sec:app_window_analysis}).

\begin{table}[!t]
\centering
\caption{\textbf{Effect of the initial window radius $a_0$.} Using an intermediate LoFT checkpoint, we compare sampling rates on matched SpatialBench scenes (top) and report extended VRBench results by clip length (bottom). The adaptive radius follows Eq.~\eqref{eq:adaptive_a0}. \textbf{Bold} and \underline{underlined} scores rank first and second within each block. Rounding can make differently ranked values appear equal.}
\label{tab:app_loft_window_mechanism}
\small
\setlength{\tabcolsep}{4.5pt}
\renewcommand{\arraystretch}{1.04}
\resizebox{\linewidth}{!}{%
\begin{tabular}{@{}ll*{7}{c}@{}}
\toprule
 & & \multicolumn{2}{c}{\textbf{Depth}} & \multicolumn{2}{c}{\textbf{Camera pose}} & \multicolumn{3}{c}{\textbf{Trajectory}} \\
\cmidrule(lr){3-4}\cmidrule(lr){5-6}\cmidrule(lr){7-9}
Benchmark / Sampling & Initial radius $a_0$ & AbsRel$\downarrow$ & $\delta_{1.03}\uparrow$ & AUC@3$\uparrow$ & AUC@30$\uparrow$ & ATE$\downarrow$ & RPE$_t$$\downarrow$ & RPE$_r$$\downarrow$ \\
\midrule
\multicolumn{9}{@{}l}{\textbf{Matched SpatialBench Continuous scenes} (81 scenes with valid dense GT depth)} \\
\multirow{3}{*}{Medium, stride-2 ($N\le 50$ for 78/81)} & Fixed $a_0 = 1$ & 0.0860 & \underline{0.6474} & \textbf{0.4240} & \textbf{0.8187} & \textbf{0.2039} & \textbf{0.0773} & \underline{1.0500} \\
 & Fixed $a_0 = 3$ & \textbf{0.0857} & 0.6428 & 0.4186 & 0.8152 & 0.2482 & 0.0793 & 1.1164 \\
 & Adaptive $a_0(N)$ & \underline{0.0860} & \textbf{0.6476} & \underline{0.4232} & \underline{0.8185} & \underline{0.2409} & \underline{0.0782} & \textbf{1.0498} \\
\cmidrule(lr){1-9}
\multirow{3}{*}{Medium, full} & Fixed $a_0 = 1$ & \textbf{0.0829} & 0.6436 & 0.4163 & 0.8155 & 0.2571 & 0.0696 & 0.7886 \\
 & Fixed $a_0 = 3$ & 0.0857 & \textbf{0.6504} & \textbf{0.4195} & \textbf{0.8173} & \textbf{0.2300} & \underline{0.0663} & \textbf{0.7405} \\
 & Adaptive $a_0(N)$ & \underline{0.0844} & \underline{0.6463} & \underline{0.4195} & \underline{0.8163} & \underline{0.2318} & \textbf{0.0652} & \underline{0.7843} \\
\cmidrule(lr){1-9}
\multirow{3}{*}{Dense, half ($\le 1{,}000$ frames, stride-2)} & Fixed $a_0 = 1$ & \underline{0.0760} & 0.6487 & 0.3910 & 0.7994 & 0.4313 & 0.0697 & \textbf{0.5385} \\
 & Fixed $a_0 = 3$ & 0.0766 & \textbf{0.6537} & \textbf{0.3969} & \textbf{0.8056} & \textbf{0.2879} & \underline{0.0625} & \underline{0.5489} \\
 & Adaptive $a_0(N)$ & \textbf{0.0759} & \underline{0.6521} & \underline{0.3958} & \underline{0.8052} & \underline{0.3029} & \textbf{0.0619} & 0.5711 \\
\cmidrule(lr){1-9}
\multirow{3}{*}{Dense, full ($\le 1{,}000$ frames)} & Fixed $a_0 = 1$ & 0.0766 & 0.6350 & 0.3679 & 0.7862 & 0.5453 & 0.0730 & 0.4341 \\
 & Fixed $a_0 = 3$ & \underline{0.0756} & \textbf{0.6448} & \textbf{0.3773} & \underline{0.7963} & \underline{0.3743} & \underline{0.0585} & \underline{0.4241} \\
 & Adaptive $a_0(N)$ & \textbf{0.0756} & \underline{0.6441} & \underline{0.3760} & \textbf{0.7969} & \textbf{0.3526} & \textbf{0.0557} & \textbf{0.4231} \\
\midrule
\multicolumn{9}{@{}l}{\textbf{Extended VRBench} (source recordings evaluated with up to 1,000 frames each)} \\
\multirow{4}{*}{All recordings (186)} & Fixed $a_0 = 1$ & 0.0777 & 0.5985 & 0.3462 & 0.7762 & 0.9096 & 0.1110 & 0.8022 \\
 & Fixed $a_0 = 3$ & \underline{0.0769} & \textbf{0.6044} & \textbf{0.3560} & 0.7872 & 0.6997 & 0.1038 & 0.7646 \\
 & Fixed $a_0 = 5$ & 0.0770 & \underline{0.6043} & \underline{0.3557} & \underline{0.7888} & \textbf{0.6544} & \textbf{0.1005} & \textbf{0.7343} \\
 & Adaptive $a_0(N)$ & \textbf{0.0768} & 0.6024 & 0.3517 & \textbf{0.7888} & \underline{0.6594} & \underline{0.1005} & \underline{0.7548} \\
\cmidrule(lr){1-9}
\multirow{4}{*}{Long subset, $N\ge 100$ (117)} & Fixed $a_0 = 1$ & 0.0628 & 0.6385 & 0.3637 & 0.7936 & 1.4225 & 0.1650 & 0.9348 \\
 & Fixed $a_0 = 3$ & \textbf{0.0614} & \textbf{0.6448} & \textbf{0.3755} & 0.8101 & 1.0884 & 0.1530 & 0.9058 \\
 & Fixed $a_0 = 5$ & 0.0615 & 0.6428 & \underline{0.3745} & \textbf{0.8142} & \textbf{1.0164} & \textbf{0.1479} & \textbf{0.8570} \\
 & Adaptive $a_0(N)$ & \underline{0.0614} & \underline{0.6438} & 0.3724 & \underline{0.8135} & \underline{1.0245} & \underline{0.1483} & \underline{0.8593} \\
\bottomrule
\end{tabular}%
}
\end{table}

On VRBench, replacing the local steps with full attention reduces pose accuracy and increases ATE more than eightfold relative to fixed $a_0=1$ (Table~\ref{tab:app_loft_window_ablation}). On the 14 unordered scenes from ETH3D and HiRoom, full attention lowers trajectory error (Table~\ref{tab:app_loft_unordered_window}).

The benefit of wider windows depends on clip length and sampling density. On 81 matched SpatialBench scenes (Table~\ref{tab:app_loft_window_mechanism}), increasing $a_0$ from $1$ to $3$ lowers absolute trajectory error by $31.4\%$ on full-rate Dense clips but raises it by $21.7\%$ on stride-2 Medium clips. At $a_0=3$, the fourth window spans 49 frames, nearly the entire clip for many of the shorter inputs. Compared with fixed $a_0=1$, the adaptive rule reduces this error by $35.3\%$ on full-rate Dense clips and by $27.5\%$ on extended VRBench.

\subsection{Inference Efficiency}
\label{sec:inference_cost}

\begin{table}[!t]
\centering
\caption{\textbf{Inference cost per forward pass on one NVIDIA RTX PRO 5000 (72\,GB).} Each $S\times S$ frame contributes $(S/p)^2$ patch tokens ($p=16$ for LoFT, VGGT-$\Omega$, and $\pi^4$, $14$ otherwise). Shared parameters count once. OOM denotes out of memory. The gray row is unranked.}
\label{tab:inference_cost}
\small
\setlength{\tabcolsep}{4.5pt}
\renewcommand{\arraystretch}{1.05}
\begin{adjustbox}{max width=\linewidth}
\begin{tabular}{@{}lrrrrrrrrr@{}}
\toprule
\textbf{Method} & & & & \multicolumn{3}{c}{\textbf{100 frames}} & \multicolumn{3}{c}{\textbf{500 frames}} \\
\cmidrule(lr){5-7}\cmidrule(lr){8-10}
& \shortstack[r]{Params\\(M)} & \shortstack[r]{$S$\\(px)} & \shortstack[r]{Patch\\tokens} & \shortstack[r]{Mem.\\(GiB)} & \shortstack[r]{Lat.\\(s)} & \shortstack[r]{Comp.\\(PFLOPs)} & \shortstack[r]{Mem.\\(GiB)} & \shortstack[r]{Lat.\\(s)} & \shortstack[r]{Comp.\\(PFLOPs)} \\
\midrule
MapAnything~\cite{keetha2026mapanything} & 1,228.5 & 518 & 1,369 & 16.14 & 7.67 & 1.32 & 62.28 & 130.02 & 25.05 \\
VGGT~\cite{wang2025vggt} & 1,256.5 & 518 & 1,369 & 13.08 & 12.52 & 2.17 & 48.13 & 239.98 & 47.98 \\
4RC~\cite{luo20264rc} & 1,520.1 & 504 & 1,296 & 21.64 & 11.42 & 1.85 & \multicolumn{3}{c}{OOM} \\
$\pi^3$~\cite{wang2026pi} & 958.7 & 504 & 1,296 & 8.62 & 8.65 & 1.54 & 28.76 & 163.67 & 32.64 \\
DA3-Giant~\cite{lin2025depth} & 1,355.7 & 504 & 1,296 & 20.94 & 11.40 & 1.84 & \multicolumn{3}{c}{OOM} \\
DVLT~\cite{burzio2026d} & 117.1 & 504 & 1,296 & 9.72 & 5.78 & 0.95 & 22.35 & 109.34 & 21.38 \\
Solv3R~\cite{kwak2026solv3r} & 117.4 & 504 & 1,296 & \textbf{4.45} & 5.97 & 0.95 & \textbf{20.49} & 110.16 & 21.39 \\
VGGT-$\Omega$~\cite{wang2026vggt} & 1,143.8 & 512 & 1,024 & 11.79 & 6.58 & 1.06 & 41.86 & 113.30 & 22.15 \\
$\pi^4$~\cite{wang2026pi4foundationmodel4d} & 364.0 & 512 & 1,024 & 7.37 & 5.56 & 0.91 & 31.29 & 94.12 & 18.41 \\
\midrule
\textcolor{black!50}{LoFT (fixed $a_0=1$)} & \textcolor{black!50}{514.5} & \textcolor{black!50}{512} & \textcolor{black!50}{1,024} & \textcolor{black!50}{9.42} & \textcolor{black!50}{4.76} & \textcolor{black!50}{0.73} & \textcolor{black!50}{39.39} & \textcolor{black!50}{74.51} & \textcolor{black!50}{14.31} \\
\textbf{LoFT} & 514.5 & 512 & 1,024 & 9.42 & \textbf{4.79} & \textbf{0.74} & 39.39 & \textbf{75.09} & \textbf{14.50} \\
\bottomrule
\end{tabular}
\end{adjustbox}
\end{table}

Table~\ref{tab:inference_cost} and Fig.~\ref{fig:inference_cost} report per-sequence inference costs. We evaluate \mbox{VGGT-$\Omega$} and the $\pi^4$ geometry model (including its metric head) at $512\times512$, matching LoFT's resolution and patch count. We use MapAnything's memory-saving mode. LoFT has $514.5$M parameters, less than half as many as VGGT-$\Omega$ or VGGT.

LoFT has $27.2\%$ lower latency than \mbox{VGGT-$\Omega$} at 100 frames and $33.7\%$ lower latency at 500 frames. At 500 frames, its latency is also $31.3\%$ lower than DVLT's and $31.8\%$ lower than Solv3R's at their respective resolutions. At both lengths, LoFT uses fewer FLOPs than $\pi^4$ but has higher peak memory usage.

\clearpage
\begin{figure}[!t]
\centering
\includegraphics[width=\linewidth]{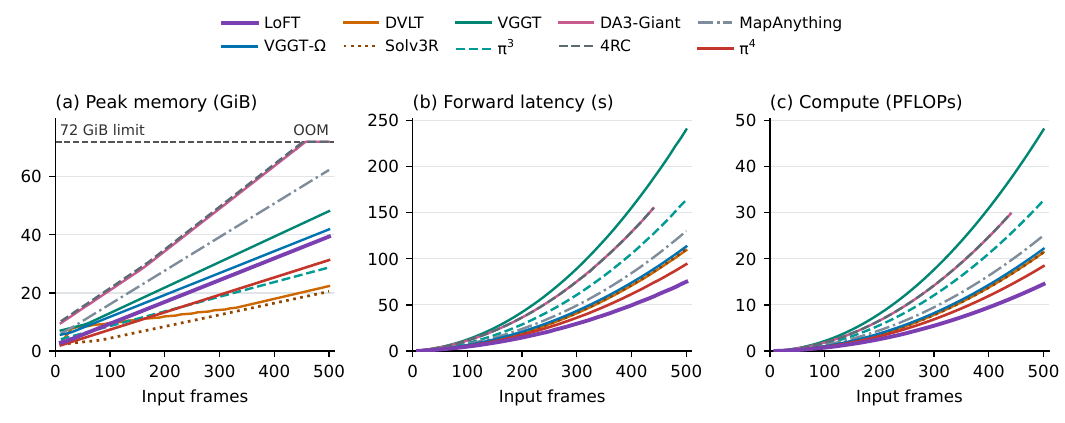}
\caption{\textbf{Inference cost versus clip length} under the settings of Table~\ref{tab:inference_cost}. We sample every 10 frames from 10 to 500. DA3-Giant and 4RC run out of memory at 450 frames.}
\label{fig:inference_cost}
\end{figure}

\subsection{Discussion and Limitations}
\label{subsec:discussions}

LoFT reconstructs static and dynamic scenes without auxiliary cross-view matching, ray, or point-track supervision~\cite{lin2025depth,wang2025vggt,wang2026pi4foundationmodel4d,fang2026moremotionawarefeedforward4d}. When a moving object fills the frame, however, visual cues alone may be insufficient to distinguish object motion from camera motion. The interaction between camera and depth estimates is also limited. LB2 uses a fixed damping schedule $\alpha_k$, and the DPT head decodes depth only once from features at the midpoint and end of each loop. Learning the step sizes or feeding intermediate depth estimates back into LB2 could improve geometric consistency at additional computational cost. Finally, training clips contain at most 64 frames. Training on longer clips with varying initial radii could improve long-range reconstruction.

Like other looped transformers~\cite{ICLR2024_b8402301,dehghani2019universaltransformers,burzio2026d,kwak2026solv3r}, LoFT increases computational depth by reusing weights across iterations. This approach has also been used in a 750B-parameter model~\cite{zai2026glm54}. In LoFT, each iteration refines a representation of the same input video. Diffusion models reuse a network to denoise a sample across successive noise levels~\cite{ho2020denoising}. Looped-DiT~\cite{chng2026looped} shows that combining these two forms of iteration can outperform adding denoising steps alone at matched compute. A natural extension of LoFT would use the same scene representation to predict 3D geometry with deterministic heads and synthesize novel views with a generative head, allowing geometric constraints and generative priors to reinforce each other.

\endgroup
\section{Conclusion}
\label{sec:conclusion}
We presented LoFT, a two-loop transformer for geometric reconstruction from video. The first loop exploits temporal continuity by alternating attention over progressively wider temporal windows with full-clip attention, while the second jointly refines visual features and camera estimates through explicit camera-state feedback. Both loops share their respective parameters across iterations. At inference, LoFT adapts the temporal windows to the length of the input video without changing the model weights. Trained on 80 public dataset sources, LoFT achieves the best overall results for camera pose and depth estimation across SpatialBench Continuous, ClassicBench, and VRBench. Future work will explore how LoFT's geometric features transfer to other video understanding tasks.

\clearpage

{
    \small
    \bibliographystyle{ieeenat_fullname}
    \bibliography{paper}
}

\clearpage
\appendix
\renewcommand{\thefigure}{A\arabic{figure}}
\renewcommand{\thetable}{A\arabic{table}}
\setcounter{figure}{0}
\setcounter{table}{0}
\section{Training Dataset and Preprocessing Details}
\label{sec:app_dataset_details}

Our training corpus draws on 80 publicly available dataset sources, including released datasets and synthetic data generated with Infinigen~\cite{raistrick2023infinite} and RoboTwin~\cite{chen2025robotwin}.
Together, these sources provide approximately 2.97M sequences and 961.8M images.
Of these sources, 30 are real and 50 are synthetic, with 40 classified as static and 40 as dynamic.
The sources cover continuous video and unordered multi-view images.
Table~\ref{tab:training_datasets} lists sampling shares and view selection strategies.

\subsection{Data Preprocessing}

\paragraph{Sequence organization.}
For datasets with official training, validation, and test splits, we use only the training split for model training.
For datasets with multiple camera trajectories in the same scene, we treat each trajectory as a separate training sequence.
Each sequence contains corresponding RGB images, depth maps, and camera parameters.
For continuous camera trajectories, we preserve the original frame order. For unordered multi-view data, we group images by scene.

\paragraph{Data filtering.}
We combine automatic checks with manual review to improve the quality of training data and supervision.
We remove corrupted images, severe overexposure or underexposure, and frames dominated by low texture or close-range occlusion.
Exposure checks flag images with large proportions of near-black or near-white pixels; during review, we also consider local image structure to avoid discarding dark or bright scenes with clear visual details.
We assess texture using Sobel edge density, feature-point counts, and their spatial distribution.
For depth, we use available validity and background masks to exclude invalid or saturated values and spurious depths assigned to sky or artificial background regions.
We also check for extensive missing depth and degenerate depth maps.

We further verify correspondence between RGB images, depth maps, and camera parameters across adjacent frames, flagging misaligned RGB and depth frames as well as discrepancies between observed viewpoint changes and camera annotations (e.g., viewpoint changes with unchanged camera poses, or identical frames assigned substantially different poses).
We remove frames with confirmed errors and exclude entire sequences when these errors persist.
During training, we also monitor unusual loss fluctuations and trace them back to the corresponding samples for review and iterative data cleaning.

\paragraph{Covisibility.}
For static multi-view data, we compute covisibility to select overlapping views when frame order or spacing alone cannot ensure sufficient overlap.
Similar to MapAnything~\cite{keetha2026mapanything}, we project valid depth points from a source view into a target view and compare their projected depths with the target depth map.
For a source pixel $p$ in view $i$, let $p'$ and $z_{i\rightarrow j}(p)$ denote its projected location and depth in view $j$.
A projection is consistent if it lies within the target image, has positive depth and valid target depth, and satisfies
\begin{equation}
\left|z_{i\rightarrow j}(p)-D_j(p')\right|
<\tau_{\mathrm{abs}}+\tau_{\mathrm{rel}}z_{i\rightarrow j}(p),
\label{eq:supp_depth_consistency_check}
\end{equation}
where $D_j$ is the target depth map, and $\tau_{\mathrm{abs}}=0.02$ (in input depth units) and $\tau_{\mathrm{rel}}=0.02$ are the default absolute and relative depth tolerances.
We define directional covisibility as
\begin{equation}
\operatorname{Cov}_{i\rightarrow j}=\frac{|\mathcal M_{i\rightarrow j}|}{|\mathcal V_i|},
\label{eq:supp_covisibility}
\end{equation}
where $\mathcal V_i$ contains the valid source depth pixels and $\mathcal M_{i\rightarrow j}$ contains those with consistent projections ($\operatorname{Cov}_{i\rightarrow j}=0$ when $\mathcal V_i$ is empty).
Mutual covisibility is defined as $\min(\operatorname{Cov}_{i\rightarrow j},\operatorname{Cov}_{j\rightarrow i})$ and is used for view sampling and reference selection below.

\paragraph{Depth consistency filtering.}
For real static data requiring further depth cleaning, we assess depth reliability using the same cross-view check.
For each pixel, we count consistent and inconsistent observations across views, denoted by $n_i^{+}(p)$ and $n_i^{-}(p)$.
We compute a Laplace-smoothed consistency score
\begin{equation}
s_i(p)=\frac{n_i^{+}(p)+1}{n_i^{+}(p)+n_i^{-}(p)+2}.
\label{eq:supp_laplace_consistency}
\end{equation}
We discard pixels below dataset-specific thresholds before depth fusion.

\begin{figure}[!t]
\centering
\includegraphics[width=\textwidth]{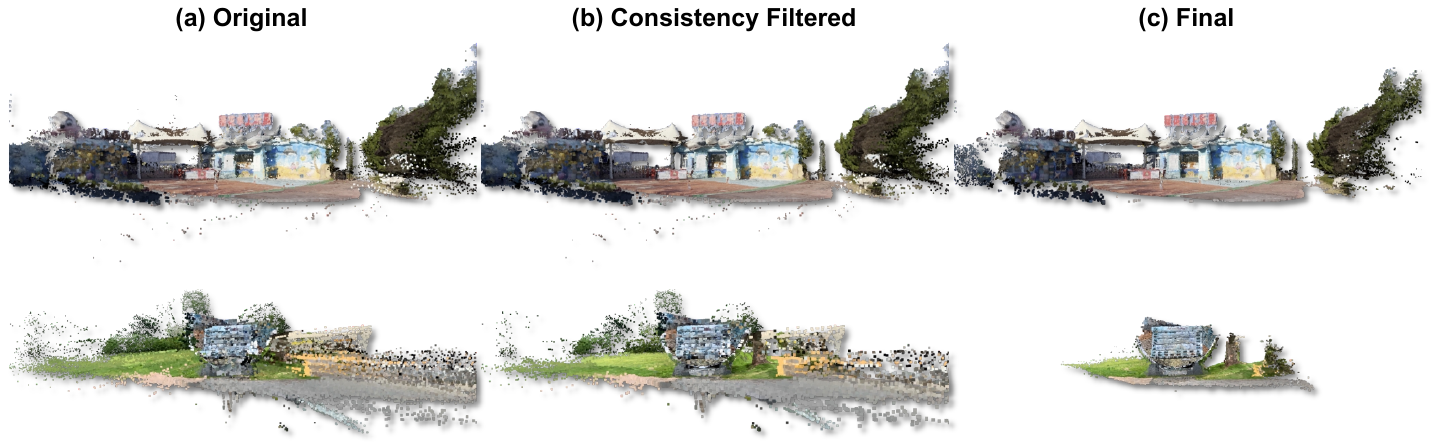}
\caption{\textbf{Depth preprocessing on DL3DV~\cite{ling2024dl3dv} and Map-free~\cite{arnold2022map}.} Each row shows point clouds from (a) COLMAP MVS depths released by CUT3R~\cite{wang2025continuous}, (b) consistency filtering, and (c) depth filtering and fusion.}
\label{fig:depth_filter_fusion}
\end{figure}

\paragraph{Depth filtering and fusion.}
Drawing on prior stereo matching and multi-view fusion methods~\cite{bleyer2011patchmatch,schonberger2016pixelwise}, we further filter and fuse depth observations across views for selected sources.
We select up to 12 reference views using mutual covisibility; where temporal priority is enabled, we first select up to six neighbors within six frames in either direction with mutual covisibility above $0.25$, filling remaining slots with other positively covisible views.
All checks and fusion operate at the native depth resolution.

For a pixel $p$ in view $i$, we project its depth into reference view $j$ at $p'$ and back-project the observed depth $D_j(p')$ into view $i$ at $\hat p$.
We check relative depth error, round-trip reprojection error, and normal agreement:
\begin{equation}
\begin{aligned}
e_d^{ij}(p)&=\frac{|z_{i\rightarrow j}(p)-D_j(p')|}{D_j(p')},\\
e_p^{ij}(p)&=\|\hat p-p\|_2,\\
e_n^{ij}(p)&=\arccos\!\left(\mathbf n_i(p)^\top\mathbf n_j(p')\right),
\end{aligned}
\label{eq:supp_fusion_errors}
\end{equation}
with unit normals expressed in the same world coordinate system.
Let the binary indicator $v_{ij}(p)=1$ if the projections, depths, and normals are valid and
\begin{equation}
e_d^{ij}(p)\le 0.01,\quad
e_p^{ij}(p)\le 1\text{ pixel},\quad
e_n^{ij}(p)\le 10^\circ,
\label{eq:supp_fusion_thresholds}
\end{equation}
and $v_{ij}(p)=0$ otherwise.
We retain pixels supported by at least four views, including view $i$ itself:
\begin{equation}
\mathcal R_i=\left\{p\in\mathcal V_i^{\mathrm{pre}}:
1+\sum_{j\in\mathcal N_i}v_{ij}(p)\ge 4\right\},
\label{eq:supp_fusion_retention}
\end{equation}
where $\mathcal N_i$ is the reference set and $\mathcal V_i^{\mathrm{pre}}$ contains pixels passing validity checks and any applicable consistency prefilter.

We then project the retained original depths from reference views into view $i$ with per-view z-buffering.
Let $\mathcal Z_i(p)$ collect the resulting candidates (one value per contributing view).
For a nonempty candidate set, we compute its median and retain depths within $1\%$ relative tolerance:
\begin{equation}
\begin{aligned}
\tilde z_i(p)&=\operatorname{median}\mathcal Z_i(p),\\
\mathcal Z_i^*(p)&=\left\{z\in\mathcal Z_i(p):
\frac{|z-\tilde z_i(p)|}{\tilde z_i(p)}\le 0.01\right\}.
\end{aligned}
\label{eq:supp_fusion_candidates}
\end{equation}
Missing or rejected depths are filled only when at least three reference views agree:
\begin{equation}
D_i^{\mathrm{final}}(p)=
\begin{cases}
D_i(p), & p\in\mathcal R_i,\\
\operatorname{median}\mathcal Z_i^*(p),
& p\notin\mathcal R_i,\ |\mathcal Z_i^*(p)|\ge 3,\\
0, & \text{otherwise}.
\end{cases}
\label{eq:supp_fused_depth}
\end{equation}
Empty candidate sets remain invalid, and filled depths are never reused to fill other views.
Figure~\ref{fig:depth_filter_fusion} illustrates point clouds across these preprocessing stages.

\subsection{Sampling Strategy and Data Augmentation}

\paragraph{Dataset sampling.}
We balance dataset size and scene diversity using the eligible image count $I_d$ and sequence count $Q_d$ of each source $d$.
The initial sampling score is
\begin{equation}
u_d=\beta_d\sqrt{I_dQ_d},
\end{equation}
with $\beta_d=1$ for sources with continuous trajectories and $\beta_d=0.5$ for discontinuous multi-view sources.
We cap each source's sampling share at $5\%$ and redistribute the excess among uncapped sources proportionally:
\begin{equation}
p_d=\min(0.05,Z u_d),\qquad \sum_d p_d=1,
\end{equation}
where $Z$ enforces normalization.
Within each source, eligible sequences are sampled in shuffled cycles (Table~\ref{tab:training_datasets}).
On each GPU, we also sample clip length $N$ from $1$--$32$ in phase~1 and $1$--$64$ in phase~2 (upweighting multi-frame clips of $2$--$16$ frames relative to single-image and longest-clip draws).

\paragraph{View sampling.}
For continuous trajectories, we sample views within source-specific frame-interval ranges, prioritizing forward paths reaching the target clip length and requiring mutual covisibility $\ge 0.10$ between consecutive sampled views on sources with potential trajectory jumps.
For unordered static multi-view data, we construct sequences via random walks over overlapping covisible edges (allowing reverse traversal or view repetition only when forward paths are exhausted).

\paragraph{Geometric and appearance augmentation.}
Following VGGT-$\Omega$~\cite{wang2026vggt}, we keep the input area close to $512^2$ pixels while sampling aspect ratio $\gamma=H/W$ uniformly from $[0.33,1.33]$ in phase~1 and $[0.30,1.50]$ in phase~2, setting $H\approx 512\sqrt{\gamma}$ and $W\approx 512/\sqrt{\gamma}$ rounded to multiples of 16.
Random-scale cropping and resizing vary the field of view, and $90^\circ/180^\circ/270^\circ$ rotations are applied with probability $0.01$, updating RGB images, depths, intrinsics, and extrinsics consistently.
For appearance, we apply color jitter with probability $0.90$ (strength $0.5$ for brightness/contrast/saturation, $0.1$ for hue), and independently enable grayscale conversion, JPEG compression (quality $50$--$99$), and downsampling blur (scale $[0.5,1.0]$) with probability $0.05$ each.
Within a clip, frames share geometric parameters with probability $0.95$ and independently share appearance parameters with probability $0.95$.

\begin{table}[p]
\centering
\begingroup
\fontsize{7.5}{9.1}\selectfont
\setlength{\tabcolsep}{2.8pt}
\renewcommand{\arraystretch}{1.07}
\caption[Training datasets and view sampling.]{\textbf{Training datasets and view sampling.}
\textbf{P1} marks sources used in phase~1 and the ablations in Table~\ref{tab:ablation}. \textbf{Share} is the phase-2 sampling percentage. Motion labels indicate the predominant type. The real sources BlendedMVG, AerialMegaDepth, OmniObject3D, and HM3D include views rendered from scans or reconstructions.
Interval specifies frame spacing. Covis.\ denotes covisibility sampling. Interval + Covis.\ requires mutual covisibility $\ge 0.10$ between consecutive views. LOD limits the angle between optical axes to $90^\circ$. For TartanAir~v2 and TartanGround, the second interval applies to the bottom camera.}
\label{tab:training_datasets}
\begin{tabular}{@{}>{\raggedleft\arraybackslash}p{1.9em}>{\raggedright\arraybackslash}p{15.6em}>{\centering\arraybackslash}p{1.6em}>{\centering\arraybackslash}p{4.3em}>{\centering\arraybackslash}p{4.0em}>{\raggedright\arraybackslash}p{11.5em}>{\raggedleft\arraybackslash}p{3.3em}>{\raggedright\arraybackslash}p{9.8em}@{}}
\toprule
\textbf{No.} & \textbf{Dataset} & \textbf{P1} & \textbf{Origin} & \textbf{Motion} & \textbf{Scene type} & \textbf{Share} & \textbf{Sampling strategy} \\
\midrule
1 & ASE~\cite{avetisyan2024scenescript} & \cmark & Synthetic & Static & Indoor/Egocentric & 5.000 & Interval $[1,5]$ + Covis. \\
2 & BEHAVIOR-1K~\cite{li2023behavior} & \cmark & Synthetic & Dynamic & Robotic manipulation & 5.000 & Interval $[1,48]$ \\
3 & CO3Dv2~\cite{reizenstein2021common} & \cmark & Real & Static & Object & 5.000 & Interval $[1,24]$ \\
4 & HM3D~\cite{ramakrishnan2021habitat} & \cmark & Real & Static & Indoor & 5.000 & Covis. \\
5 & LOD~\cite{wang2026relightformer} & -- & Synthetic & Static & Object & 5.000 & View angle $\le90^\circ$ \\
6 & PhysInOne~\cite{zhou2026physinone} & -- & Synthetic & Dynamic & Indoor/Outdoor & 5.000 & Interval $[1,12]$ \\
7 & RoboTwin~\cite{chen2025robotwin} & \cmark & Synthetic & Dynamic & Robotic manipulation & 5.000 & Interval $[1,48]$ \\
8 & SDG-SynHuman~\cite{agarwal2026cosmos} & \cmark & Synthetic & Dynamic & Human-centric & 5.000 & Interval $[1,72]$ \\
9 & WildRGB-D~\cite{xia2024rgbd} & -- & Real & Static & Object & 4.757 & Interval $[1,24]$ \\
10 & Stereo Dataset~\cite{cui2026stereogenbench} & -- & Synthetic & Dynamic & Indoor/Outdoor & 4.720 & Interval $[1,8]$ \\
11 & TartanAir v2~\cite{wang2020tartanair} & \cmark & Synthetic & Static & Indoor/Outdoor & 4.544 & Interval $[1,24]$ / $[1,6]$ \\
12 & VPM-Data~\cite{jeon2026learning} & -- & Synthetic & Dynamic & Robotic manipulation/Outdoor & 4.147 & Interval $[1,8]$ \\
13 & TartanGround~\cite{patel2025tartanground} & \cmark & Synthetic & Static & Indoor/Outdoor & 4.035 & Interval $[1,12]$ / $[1,3]$ \\
14 & SceneNet RGB-D~\cite{mccormac2017scenenet} & \cmark & Synthetic & Static & Indoor & 3.396 & Interval $[1,6]$ + Covis. \\
15 & MegaSynth~\cite{jiang2025megasynth} & \cmark & Synthetic & Static & Indoor & 2.734 & Covis. \\
16 & RoboDojo~\cite{chen2026robodojo} & -- & Synthetic & Dynamic & Robotic manipulation & 2.693 & Interval $[1,8]$ \\
17 & uCO3D~\cite{liu2025uncommon} & -- & Real & Static & Object & 2.541 & Interval $[1,24]$ \\
18 & ParallelDomain-4D~\cite{van2024generative} & \cmark & Synthetic & Dynamic & Driving & 2.168 & Interval $[1,24]$ \\
19 & Taskonomy~\cite{zamir2018taskonomy} & \cmark & Real & Static & Indoor & 2.026 & Covis. \\
20 & AgiBot World Challenge 2026 (Sim)~\cite{yin2026genie} & -- & Synthetic & Dynamic & Robotic manipulation & 1.983 & Interval $[1,16]$ \\
21 & OmniWorld Game~\cite{zhou2025omniworld} & \cmark & Synthetic & Dynamic & Indoor/Outdoor & 1.576 & Interval $[1,24]$ \\
22 & ARKitScenes~\cite{baruch2021arkitscenes} & \cmark & Real & Static & Indoor & 1.469 & Interval $[1,6]$ + Covis. \\
23 & DL3DV-10K~\cite{ling2024dl3dv} & \cmark & Real & Static & Indoor/Outdoor & 1.379 & Interval $[1,24]$ + Covis. \\
24 & Argoverse 2~\cite{wilson2023argoverse} & -- & Real & Dynamic & Driving & 1.300 & Interval $[1,8]$ \\
25 & BEDLAM2.0~\cite{NEURIPS2025_459284de} & -- & Synthetic & Dynamic & Human-centric & 1.123 & Interval $[1,8]$ \\
26 & AgiBot World Challenge 2025 (Sim)~\cite{world2025agibot} & \cmark & Synthetic & Dynamic & Robotic manipulation & 0.991 & Interval $[1,72]$ \\
27 & LIBERO-Plus~\cite{Fei_2026_CVPR} & \cmark & Synthetic & Dynamic & Robotic manipulation & 0.948 & Interval $[1,32]$ \\
28 & CA-1M~\cite{lazarow2025cubify} & -- & Real & Static & Indoor & 0.933 & Interval $[1,6]$ + Covis. \\
29 & Syn4D~\cite{jiang2026syn4d} & \cmark & Synthetic & Dynamic & Indoor/Outdoor & 0.911 & Interval $[1,32]$ \\
30 & OmniScene~\cite{zhou2026x} & -- & Synthetic & Static & Indoor/Outdoor & 0.906 & Interval $[1,3]$ \\
31 & BEDLAM~\cite{black2023bedlam} & \cmark & Synthetic & Dynamic & Human-centric & 0.748 & Interval $[1,48]$ \\
32 & OmniObject3D~\cite{wu2023omniobject3d} & -- & Real & Static & Object & 0.662 & Interval $[1,9]$ \\
33 & WorldRover~\cite{xu2026worldrover} & -- & Synthetic & Static & Egocentric & 0.613 & Interval $[1,12]$ \\
34 & Waymo Open Dataset~\cite{sun2020scalability} & -- & Real & Dynamic & Driving & 0.610 & Interval $[1,10]$ \\
35 & ScanNet~\cite{dai2017scannet} & \cmark & Real & Static & Indoor & 0.556 & Interval $[1,36]$ + Covis. \\
36 & SceneFlow~\cite{mayer2016large} & -- & Synthetic & Dynamic & Object/Driving & 0.406 & Interval $[1,4]$ \\
37 & HOT3D~\cite{banerjee2025hot3d} & -- & Real & Dynamic & Egocentric/Object & 0.365 & Interval $[1,8]$ \\
38 & StaticThings3D~\cite{schroppel2022benchmark} & -- & Synthetic & Static & Object & 0.316 & Interval $[1,12]$ + Covis. \\
39 & StaDy4D~\cite{Tsui_2026_CVPR} & -- & Synthetic & Dynamic & Driving & 0.306 & Interval $[1,8]$ \\
40 & ScanNet++ v2~\cite{yeshwanth2023scannet++} & \cmark & Real & Static & Indoor & 0.293 & Interval $[1,6]$ + Covis. \\
\bottomrule
\end{tabular}
\endgroup
\end{table}

\begin{table}[p]
\ContinuedFloat
\centering
\begingroup
\fontsize{7.5}{9.1}\selectfont
\setlength{\tabcolsep}{2.8pt}
\renewcommand{\arraystretch}{1.07}
\caption[]{Training datasets and view sampling (continued).}
\begin{tabular}{@{}>{\raggedleft\arraybackslash}p{1.9em}>{\raggedright\arraybackslash}p{15.6em}>{\centering\arraybackslash}p{1.6em}>{\centering\arraybackslash}p{4.3em}>{\centering\arraybackslash}p{4.0em}>{\raggedright\arraybackslash}p{11.5em}>{\raggedleft\arraybackslash}p{3.3em}>{\raggedright\arraybackslash}p{9.8em}@{}}
\toprule
\textbf{No.} & \textbf{Dataset} & \textbf{P1} & \textbf{Origin} & \textbf{Motion} & \textbf{Scene type} & \textbf{Share} & \textbf{Sampling strategy} \\
\midrule
41 & Map-free~\cite{arnold2022map} & \cmark & Real & Static & Outdoor & 0.257 & Interval $[1,36]$ + Covis. \\
42 & Kubric-4D~\cite{van2024generative} & -- & Synthetic & Dynamic & Object & 0.255 & Interval $[1,8]$ \\
43 & AirZoo~\cite{cheng2026airzoo} & -- & Synthetic & Static & Outdoor/Aerial & 0.240 & Interval $[1,48]$ + Covis. \\
44 & CarlaOcc~\cite{Feng_2026_CVPR} & -- & Synthetic & Dynamic & Driving & 0.227 & Interval $[1,12]$ \\
45 & InstructMove~\cite{zhao2026instructmove} & -- & Synthetic & Dynamic & Robotic manipulation & 0.221 & Interval $[1,16]$ \\
46 & Dynamic Replica~\cite{karaev2023dynamicstereo} & \cmark & Synthetic & Dynamic & Indoor & 0.195 & Interval $[1,32]$ \\
47 & EDEN~\cite{le2021eden} & \cmark & Synthetic & Static & Outdoor & 0.193 & Interval $[1,2]$ + Covis. \\
48 & Replica-GSO~\cite{eftekhar2021omnidata} & \cmark & Synthetic & Static & Indoor/Object & 0.189 & Covis. \\
49 & MegaDepth-X~\cite{li2026long} & -- & Real & Static & Outdoor & 0.159 & Covis. \\
50 & Lyft~\cite{lyft2019} & -- & Real & Dynamic & Driving & 0.154 & Interval $[1,8]$ \\
51 & SYNTHIA~\cite{ros2016synthia} & -- & Synthetic & Dynamic & Driving & 0.142 & Interval $[1,8]$ \\
52 & LightwheelOcc~\cite{lightwheel2024} & -- & Synthetic & Dynamic & Driving & 0.140 & Interval $[1,16]$ \\
53 & SAIL-VOS 3D~\cite{hu2021sail} & \cmark & Synthetic & Dynamic & Indoor/Outdoor & 0.124 & Interval $[1,12]$ \\
54 & DTC~\cite{dong2025digital} & -- & Real & Static & Object & 0.119 & Interval $[1,18]$ \\
55 & TartanAir~\cite{wang2020tartanair} & \cmark & Synthetic & Dynamic & Indoor/Outdoor & 0.118 & Interval $[1,36]$ \\
56 & ADT~\cite{pan2023aria} & -- & Real & Dynamic & Indoor/Egocentric & 0.113 & Interval $[1,6]$ \\
57 & ARKitScenes High Resolution~\cite{baruch2021arkitscenes} & \cmark & Real & Static & Indoor & 0.111 & Interval $[1,2]$ + Covis. \\
58 & Replica~\cite{straub2019replica} & \cmark & Synthetic & Static & Indoor & 0.107 & Covis. \\
59 & DDAD~\cite{guizilini20203d} & -- & Real & Dynamic & Driving & 0.097 & Interval $[1,16]$ \\
60 & Infinigen~\cite{raistrick2023infinite} & \cmark & Synthetic & Static & Indoor & 0.082 & Covis. \\
61 & Structured3D~\cite{zheng2020structured3d} & -- & Synthetic & Static & Indoor & 0.079 & Covis. \\
62 & BlendedMVG~\cite{yao2020blendedmvs} & \cmark & Real & Static & Indoor/Outdoor & 0.065 & Covis. \\
63 & PandaSet~\cite{xiao2021pandaset} & -- & Real & Dynamic & Driving & 0.062 & Interval $[1,16]$ \\
64 & Kubric MOVi-F~\cite{greff2022kubric} & -- & Synthetic & Dynamic & Object & 0.059 & Interval $[1,4]$ \\
65 & GraspNet-1Billion~\cite{fang2020graspnet} & \cmark & Real & Static & Object & 0.038 & Interval $[1,5]$ + Covis. \\
66 & Hypersim~\cite{roberts2021hypersim} & \cmark & Synthetic & Static & Indoor & 0.036 & Covis. \\
67 & Mapillary Metropolis~\cite{mapillary2021metropolis} & -- & Real & Dynamic & Outdoor & 0.033 & Interval $[1,4]$ \\
68 & AEO~\cite{straub2024efm3d} & -- & Real & Static & Indoor/Egocentric & 0.029 & Interval $[1,18]$ \\
69 & MegaDepth~\cite{li2018megadepth} & \cmark & Real & Static & Outdoor & 0.027 & Covis. \\
70 & AerialMegaDepth~\cite{vuong2025aerialmegadepth} & \cmark & Real & Static & Outdoor/Aerial & 0.025 & Covis. \\
71 & PointOdyssey~\cite{zheng2023pointodyssey} & \cmark & Synthetic & Dynamic & Indoor/Outdoor & 0.025 & Interval $[1,72]$ \\
72 & Virtual KITTI 2~\cite{cabon2020virtual} & \cmark & Synthetic & Dynamic & Driving & 0.024 & Interval $[1,12]$ \\
73 & ABot-World-Explorer-4D~\cite{jiang2026abot} & -- & Synthetic & Dynamic & Outdoor/Egocentric & 0.022 & Interval $[1,8]$ \\
74 & Aria Scenes~\cite{lv2025photoreal} & -- & Real & Static & Egocentric & 0.017 & Interval $[1,6]$ \\
75 & KITTI-360~\cite{liao2022kitti} & -- & Real & Dynamic & Driving & 0.014 & Interval $[1,12]$ \\
76 & MVS-Synth~\cite{huang2018deepmvs} & \cmark & Synthetic & Static & Outdoor & 0.014 & Interval $[1,12]$ \\
77 & Spring~\cite{mehl2023spring} & \cmark & Synthetic & Dynamic & Outdoor & 0.010 & Interval $[1,32]$ \\
78 & BlinkVision~\cite{li2024blinkvision} & \cmark & Synthetic & Dynamic & Indoor/Outdoor & 0.009 & Interval $[1,32]$ \\
79 & ReplicaVMAP~\cite{kong2023vmap} & \cmark & Synthetic & Static & Indoor & 0.008 & Interval $[1,48]$ + Covis. \\
80 & UnrealStereo4K~\cite{tosi2021smd} & \cmark & Synthetic & Static & Indoor/Outdoor & 0.002 & Covis. \\
\bottomrule
\end{tabular}
\endgroup
\end{table}

\FloatBarrier

\section{Benchmark Details}
\label{sec:app_benchmark_details}

\subsection{Evaluation Setup}
\label{sec:benchmark_evaluation_setup}

\paragraph{Baseline checkpoints and preprocessing.}
{\emergencystretch=1em
We use official checkpoints. For VGGT-$\Omega$~\cite{wang2026vggt}, we rank the retrained model as recommended by the authors.\footnote{\url{https://github.com/facebookresearch/vggt-omega/blob/main/reproduction.md}}
For reconstruction, we follow the SpatialBench~\cite{peng2026spatialbench} cropping protocol, align image dimensions to multiples of the patch size, and update camera intrinsics. LoFT, VGGT-$\Omega$, and $\pi^4$~\cite{wang2026pi4foundationmodel4d} use $16\times16$ patches. All other models use $14\times14$ patches.

We resize the long side to $518$\,px for VGGT and MapAnything, $512$\,px for $\pi^4$, and $504$\,px for DVLT, Solv3R, DA3-Giant, and 4RC. For models with a fixed pixel budget, we use approximately $512^2$ pixels for LoFT and Public VGGT-$\Omega$, approximately $416^2$ for Retrained VGGT-$\Omega$, and $255{,}000$ for~$\pi^3$.\par}

\subsection{Benchmark Construction}
\label{sec:benchmark_construction}

\begin{figure}[!t]
    \centering
    \includegraphics[width=\textwidth]{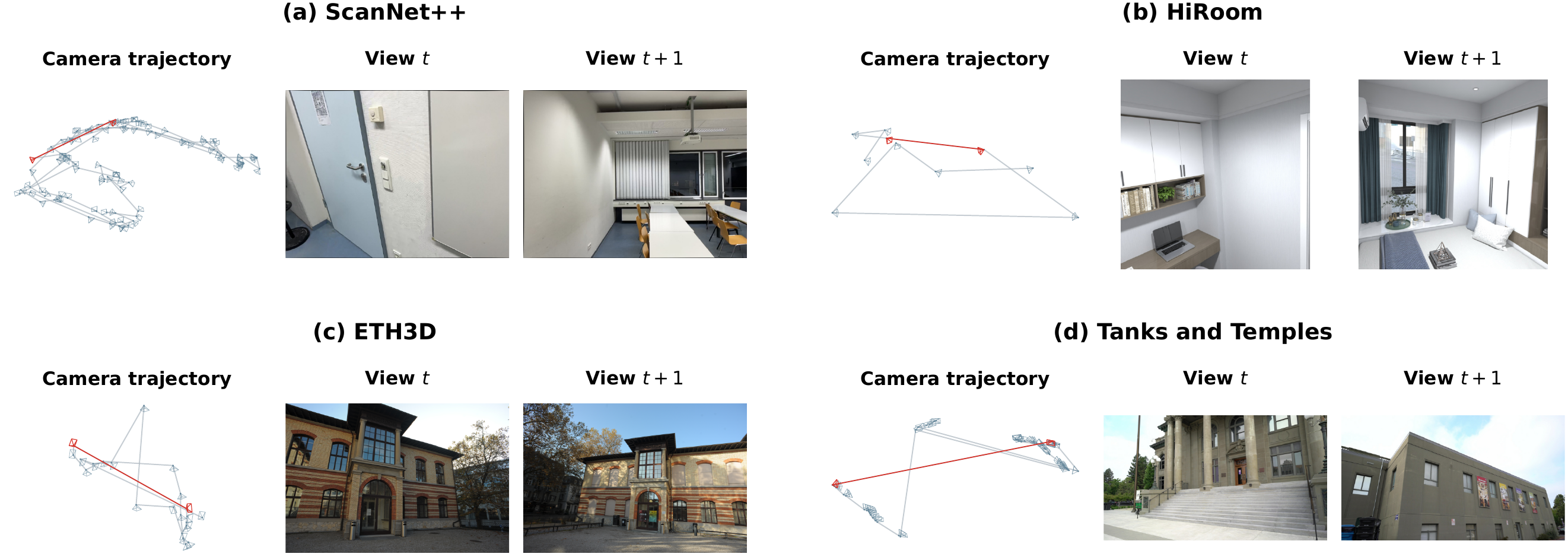}
    \caption{\textbf{Viewpoint discontinuities in SpatialBench.} Red markers on each camera trajectory identify the two adjacent views shown at right.}
    \label{fig:spatialbench_discontinuity}
\end{figure}

\paragraph{SpatialBench.}
SpatialBench Medium~\cite{peng2026spatialbench} contains 129 sequences and 8,245 images from 17 sources (Table~\ref{tab:spatialbench_statistics}).
We exclude five sources with abrupt viewpoint changes or non-sequential camera layouts (Fig.~\ref{fig:spatialbench_discontinuity}). The remaining 98 sequences form the Continuous subset in Table~\ref{tab:spatialbench}.
For Table~\ref{tab:app_loft_window_mechanism}, we match 81 scenes with valid dense ground-truth depth across the Medium and Dense splits, using up to 1,000 frames per Dense sequence.

\begin{table}[!htbp]
\centering
\caption{\textbf{SpatialBench Medium.} Length counts sampled frames per sequence. We classify continuity by source.}
\label{tab:spatialbench_statistics}
\begingroup
\fontsize{9}{10.5}\selectfont
\setlength{\tabcolsep}{2pt}
\renewcommand{\arraystretch}{1.12}
\begin{tabular*}{0.82\linewidth}{@{\extracolsep{\fill}}lrrrr@{}}
\toprule
\textbf{Dataset} & \textbf{Seq.} & \textbf{Images} & \textbf{Length} & \textbf{Continuity} \\
\midrule
7-Scenes~\cite{shotton2013scene} & 7 & 700 & 100 & Continuous \\
ADT~\cite{pan2023aria} & 4 & 400 & 100 & Continuous \\
DROID~\cite{khazatsky2024droid} & 16 & 769 & 31--100 & Continuous \\
DTU~\cite{jensen2014large} & 13 & 353 & 26--28 & Continuous \\
ETH3D~\cite{schops2017multi} & 8 & 102 & 10--22 & Discontinuous \\
HiRoom~\cite{lin2025depth} & 6 & 60 & 10 & Discontinuous \\
Neural RGB-D~\cite{azinovic2022neural} & 8 & 680 & 85 & Continuous \\
OmniWorld~\cite{zhou2025omniworld} & 5 & 364 & 24--85 & Continuous \\
RLBench~\cite{james2020rlbench} & 10 & 462 & 27--63 & Continuous \\
RoboLab~\cite{yang2026robolab} & 8 & 740 & 46--100 & Continuous \\
RoboTwin~\cite{chen2025robotwin} & 8 & 398 & 27--93 & Continuous \\
ScanNet++~\cite{yeshwanth2023scannet++} & 11 & 858 & 35--100 & Discontinuous \\
Tanks and Temples~\cite{knapitsch2017tanks} & 4 & 215 & 35--71 & Discontinuous \\
TUM RGB-D~\cite{sturm2012benchmark} & 6 & 540 & 90 & Continuous \\
Virtual KITTI 2~\cite{cabon2020virtual} & 5 & 640 & 71--200 & Continuous \\
Waymo~\cite{sun2020scalability} & 8 & 764 & 65--100 & Continuous \\
Xperience (Ropedia)~\cite{ropedia2026xperience} & 2 & 200 & 100 & Discontinuous \\
\midrule
\textbf{Full set} & {129} & {8,245} & {10--200} & Mixed \\
\textbf{Continuous subset} & {98} & {6,810} & {24--200} & Continuous \\
\bottomrule
\end{tabular*}
\endgroup
\end{table}

\begin{table}[!t]
\centering
\caption{\textbf{ClassicBench.} Length counts sampled frames per sequence. Stride is the nominal interval in source frames.}
\label{tab:classicbench_statistics}
\begingroup
\fontsize{9}{10.5}\selectfont
\setlength{\tabcolsep}{2pt}
\renewcommand{\arraystretch}{1.12}
\begin{tabular*}{0.78\linewidth}{@{\extracolsep{\fill}}lrrrr@{}}
\toprule
\textbf{Dataset} & \textbf{Seq.} & \textbf{Images} & \textbf{Length} & \textbf{Stride} \\
\midrule
7-Scenes~\cite{shotton2013scene} & 18 & 1,700 & 50--100 & 10 \\
Bonn~\cite{palazzolo2019refusion} & 24 & 1,721 & 33--129 & 10 \\
DyCheck~\cite{gao2022monocular} & 14 & 968 & 36--95 & 5 \\
KITTI~\cite{geiger2013vision} & 26 & 3,118 & 67--166 & 1--5 \\
Neural RGB-D~\cite{azinovic2022neural} & 9 & 736 & 27--112 & 15 \\
Sintel~\cite{butler2012naturalistic} & 69 & 3,192 & 20--50 & 1 \\
TUM Dynamic~\cite{sturm2012benchmark} & 9 & 804 & 68--120 & 10/40 \\
\midrule
\textbf{Total} & {169} & {12,239} & {20--166} & 1--40 \\
\bottomrule
\end{tabular*}
\endgroup
\end{table}

\begin{samepage}
\paragraph{ClassicBench.}
Drawing on prior evaluations~\cite{wang2025continuous,wang2026pi,wang2026vggt,kwak2026solv3r,luo20264rc}, we select seven reconstruction and odometry datasets for ClassicBench. The benchmark comprises 169 sequences and 12,239 images (Table~\ref{tab:classicbench_statistics}). It includes all official test recordings of 7-Scenes, all RGB-D capture trajectories of DyCheck, all 23 scenes across the albedo/clean/final renderings of Sintel (69 sequences), both color cameras from all 13 validation drives of KITTI (26 sequences), 24 Bonn sequences, 9 Neural RGB-D sequences, and 9 TUM Dynamic sequences (stride 40 on \texttt{freiburg2\_desk\_with\_person} and stride 10 on the remaining eight).\par
\end{samepage}

\paragraph{VRBench and extended VRBench.}
Table~\ref{tab:vrbench_statistics} lists the 14 sources in VRBench.
VRBench reuses the SpatialBench Continuous clips for DROID, RLBench, and RoboLab and the ClassicBench clips for Bonn, DyCheck, KITTI (left camera), Sintel (final rendering), and TUM Dynamic. The remaining 90 sequences comprise 60 clips from four official evaluation splits and 30 from our two self-collected datasets. On Stereo Dataset, we mask ground-truth depths above $80$\,m.
Combining these 90 sequences with the 98 SpatialBench Continuous and 169 ClassicBench sequences gives the Pooled set of 357 unique sequences and 29,414 images (Tables~\ref{tab:classicbench_vrbench} and~\ref{tab:app_loft_window_ablation}).
For long-horizon experiments (Section~\ref{subsec:window_analysis}, Table~\ref{tab:app_loft_window_mechanism}, and Appendix~\ref{sec:app_window_analysis}), we construct \textbf{extended~VRBench} by resampling up to 1,000 frames directly from each of 186 original video recordings across the same 14 sources. Of the resulting sequences, 117 have $N\ge100$ and 60 have $N>500$.

\begin{table}[!htbp]
\centering
\caption{\textbf{VRBench.} Length counts sampled frames per sequence.}
\label{tab:vrbench_statistics}
\begingroup
\fontsize{9}{10.5}\selectfont
\setlength{\tabcolsep}{2pt}
\renewcommand{\arraystretch}{1.12}
\begin{tabular*}{0.72\linewidth}{@{\extracolsep{\fill}}lrrr@{}}
\toprule
\textbf{Dataset} & \textbf{Seq.} & \textbf{Images} & \textbf{Length} \\
\midrule
Bonn~\cite{palazzolo2019refusion} & 24 & 1,721 & 33--129 \\
DROID~\cite{khazatsky2024droid} & 16 & 769 & 31--100 \\
DyCheck~\cite{gao2022monocular} & 14 & 968 & 36--95 \\
KITTI~\cite{geiger2013vision} & 13 & 1,559 & 67--166 \\
PointOdyssey~\cite{zheng2023pointodyssey} & 15 & 1,702 & 58--158 \\
RLBench~\cite{james2020rlbench} & 10 & 462 & 27--63 \\
RoboLab~\cite{yang2026robolab} & 8 & 740 & 46--100 \\
ScanNet++~\cite{yeshwanth2023scannet++} & 15 & 3,000 & 200 \\
Sintel~\cite{butler2012naturalistic} & 23 & 1,064 & 20--50 \\
Stereo Dataset~\cite{cui2026stereogenbench} & 15 & 1,215 & 81 \\
TUM Dynamic~\cite{sturm2012benchmark} & 9 & 804 & 68--120 \\
Waymo~\cite{sun2020scalability} & 15 & 2,978 & 198--199 \\
Self-collected Dataset~1 & 15 & 734 & 38--56 \\
Self-collected Dataset~2 & 15 & 736 & 39--60 \\
\midrule
\textbf{Total} & {207} & {18,452} & {20--200} \\
\bottomrule
\end{tabular*}
\endgroup
\end{table}

\FloatBarrier

\section{Extended Ablations}
\label{sec:app_window_analysis}

\subsection{Window Coverage, Drift Isolation, and Adaptive Tier Design}
\label{sec:app_window_coverage}

\paragraph{Window saturation on short and sparse clips.}
At the fourth local step ($a_4=8a_0$), the window covers the entire clip for a central query when $N\le 2a_4+1$ and for every query when $N\le a_4+1$.
For $a_0=3$, these limits are 49 and 25 frames, respectively.
On SpatialBench Medium at stride~2, 78 of the 81 matched clips have at most 50 frames (Table~\ref{tab:app_loft_window_mechanism}).
Increasing $a_0$ from $1$ to $3$ raises ATE in this setting but lowers it on full-rate Medium and at both sampling rates on Dense.
Among the fixed radii tested on extended VRBench, $a_0=5$ gives the lowest ATE and $a_0=3$ the highest AUC@3.

\paragraph{Fixed-anchor long-horizon drift isolation.}
From each of 72 extended VRBench recordings with at least 400 frames, we extract a 385-frame span and sample it at strides~1 and~2.
We compute ATE at the same 49 timestamps for both strides, using source-frame offsets $0,8,\ldots,384$.
Increasing $a_0$ from $1$ to $3$ lowers anchor ATE from $0.2624$ to $0.2017$ at stride~1 ($N=385$) and from $0.2198$ to $0.1546$ at stride~2 ($N=193$).
When we evaluate the central 33 frames of each span in isolation, ATE falls by only $3.3\%$.

In a separate evaluation on 149 indoor and tabletop sequences capped at 500 frames each, increasing $a_0$ from $1$ to $3$ reduces mean ATE by $12.6\%$.

\paragraph{Tier boundaries of $a_0(N)$.}
Under Eq.~\eqref{eq:adaptive_a0}, $a_0$ increases by one as $N$ crosses each threshold ($64$, $128$, $256$, and $512$).
The thresholds double, while each increase adds only 16 frames to $W_4=16a_0+1$.
For $N>64$, the coverage ratio $W_4/N$ reaches its maximum of $33/65\approx 0.51$ at $N=65$.

\clearpage
\subsection{Extended Window-Schedule Ablations}
Tables~\ref{tab:app_loft_window_ablation}--\ref{tab:app_loft_stage_attribution} compare window schedules on continuous video and unordered views.
\begin{table}[!ht]
\centering
\caption{\textbf{Window schedules at inference.} We use an intermediate LoFT checkpoint. For fixed and adaptive $a_0$, the radius doubles at each local step. All clips have $N\le200$, so $a_0(N)\in\{1,2,3\}$ (Eq.~\eqref{eq:adaptive_a0}). \textbf{Bold} and \underline{underlined} scores rank first and second within each block. Rounding can mask rank differences.}
\label{tab:app_loft_window_ablation}
\small
\setlength{\tabcolsep}{2.8pt}
\renewcommand{\arraystretch}{1.12}
\resizebox{\textwidth}{!}{%
\begin{tabular}{@{}l*{11}{c}@{}}
\toprule
 & \multicolumn{4}{c}{\textbf{Depth}} & \multicolumn{4}{c}{\textbf{Camera pose}} & \multicolumn{3}{c}{\textbf{Trajectory}} \\
\cmidrule(lr){2-5}\cmidrule(lr){6-9}\cmidrule(lr){10-12}
Schedule & AbsRel$\downarrow$ & RMSE$\downarrow$ & $\delta_{1.03}\uparrow$ & $\delta_{1.10}\uparrow$ & AUC@3$\uparrow$ & AUC@5$\uparrow$ & AUC@15$\uparrow$ & AUC@30$\uparrow$ & ATE$\downarrow$ & RPE$_t$$\downarrow$ & RPE$_r$$\downarrow$ \\
\midrule
\multicolumn{12}{l}{\textbf{SpatialBench Continuous} (98 sequences)} \\
Full attention & 0.1025 & 27.4972 & 0.6523 & 0.8488 & 0.4375 & 0.5282 & 0.7225 & 0.8188 & 1.1790 & 0.3493 & 0.7649 \\
Constant $5/5/5/5$ & \textbf{0.0726} & \underline{1.2993} & 0.6744 & 0.8658 & \textbf{0.4801} & \textbf{0.5700} & 0.7516 & \underline{0.8376} & 0.2267 & 0.0601 & \textbf{0.6682} \\
Constant $11/11/11/11$ & 0.0746 & 1.4079 & 0.6803 & 0.8678 & 0.4797 & 0.5697 & \textbf{0.7536} & \textbf{0.8376} & 0.2091 & 0.0550 & 0.7293 \\
Constant $15/15/15/15$ & 0.0764 & 1.4135 & 0.6787 & 0.8674 & 0.4778 & 0.5667 & 0.7512 & 0.8362 & 0.1928 & 0.0537 & 0.7396 \\
Fixed $a_0=1$ ($3/5/9/17$) & \underline{0.0734} & \textbf{1.2705} & 0.6765 & 0.8697 & 0.4757 & 0.5654 & 0.7479 & 0.8342 & 0.2131 & 0.0574 & 0.7459 \\
Fixed $a_0=2$ ($5/9/17/33$) & 0.0748 & 1.3417 & \underline{0.6809} & \textbf{0.8701} & \underline{0.4801} & 0.5695 & 0.7510 & 0.8365 & \textbf{0.1780} & 0.0543 & \underline{0.7025} \\
Fixed $a_0=3$ ($7/13/25/49$) & 0.0758 & 1.4076 & \textbf{0.6819} & 0.8687 & 0.4799 & \underline{0.5697} & \underline{0.7517} & 0.8366 & \underline{0.1913} & \textbf{0.0516} & 0.7084 \\
Fixed $a_0=4$ ($9/17/33/65$) & 0.0764 & 1.4086 & 0.6803 & 0.8678 & 0.4799 & 0.5694 & 0.7513 & 0.8364 & 0.2015 & \underline{0.0528} & 0.7128 \\
Adaptive $a_0(N)$ & 0.0746 & 1.3417 & 0.6784 & \underline{0.8697} & 0.4789 & 0.5684 & 0.7495 & 0.8349 & 0.1927 & 0.0529 & 0.7451 \\
\midrule
\multicolumn{12}{l}{\textbf{ClassicBench} (169 sequences)} \\
Full attention & 0.1355 & 3.1424 & 0.5265 & 0.7780 & 0.3257 & 0.4269 & 0.6451 & 0.7487 & 3.8131 & 0.6968 & 0.3611 \\
Constant $5/5/5/5$ & 0.1314 & 2.6418 & 0.5436 & 0.7924 & 0.3485 & 0.4528 & 0.6679 & 0.7631 & 0.5656 & 0.0976 & 0.3251 \\
Constant $11/11/11/11$ & \underline{0.1308} & 2.6317 & 0.5466 & 0.7944 & 0.3513 & 0.4560 & 0.6698 & 0.7650 & 0.4025 & 0.0833 & 0.3237 \\
Constant $15/15/15/15$ & \textbf{0.1305} & 2.6272 & 0.5467 & 0.7952 & 0.3513 & 0.4555 & \underline{0.6704} & \textbf{0.7659} & 0.3759 & 0.0812 & \underline{0.3229} \\
Fixed $a_0=1$ ($3/5/9/17$) & 0.1316 & 2.6602 & 0.5464 & 0.7932 & 0.3506 & 0.4549 & 0.6679 & 0.7623 & 0.5015 & 0.0885 & 0.3240 \\
Fixed $a_0=2$ ($5/9/17/33$) & 0.1311 & 2.6165 & \textbf{0.5486} & 0.7948 & 0.3554 & \underline{0.4581} & 0.6699 & 0.7646 & 0.3803 & 0.0790 & 0.3237 \\
Fixed $a_0=3$ ($7/13/25/49$) & 0.1310 & \textbf{2.6046} & \underline{0.5481} & \underline{0.7953} & \underline{0.3564} & \textbf{0.4587} & 0.6704 & \underline{0.7652} & \underline{0.3361} & 0.0787 & 0.3252 \\
Fixed $a_0=4$ ($9/17/33/65$) & 0.1310 & \underline{2.6100} & 0.5477 & \textbf{0.7954} & \textbf{0.3565} & 0.4575 & 0.6693 & 0.7649 & \textbf{0.3182} & \textbf{0.0759} & 0.3261 \\
Adaptive $a_0(N)$ & 0.1317 & 2.6497 & 0.5472 & 0.7935 & 0.3530 & 0.4576 & \textbf{0.6707} & 0.7641 & 0.3387 & \underline{0.0786} & \textbf{0.3222} \\
\midrule
\multicolumn{12}{l}{\textbf{VRBench} (207 sequences)} \\
Full attention & 0.0932 & 3.3192 & 0.5448 & 0.8080 & 0.3256 & 0.4427 & 0.6840 & 0.7944 & 2.4063 & 0.5559 & 0.8357 \\
Constant $5/5/5/5$ & 0.0853 & 1.7065 & 0.5733 & 0.8247 & 0.3860 & 0.5036 & 0.7295 & 0.8265 & 0.3638 & 0.0786 & \textbf{0.6602} \\
Constant $11/11/11/11$ & 0.0855 & 1.7142 & 0.5754 & 0.8261 & 0.3905 & 0.5082 & \underline{0.7344} & \underline{0.8294} & 0.2437 & 0.0675 & 0.6727 \\
Constant $15/15/15/15$ & 0.0859 & 1.7130 & 0.5752 & 0.8259 & 0.3906 & 0.5077 & 0.7340 & 0.8292 & 0.2259 & \underline{0.0664} & 0.6729 \\
Fixed $a_0=1$ ($3/5/9/17$) & \underline{0.0852} & 1.7069 & 0.5751 & 0.8264 & 0.3879 & 0.5056 & 0.7313 & 0.8271 & 0.2973 & 0.0726 & 0.7005 \\
Fixed $a_0=2$ ($5/9/17/33$) & 0.0856 & 1.7014 & \underline{0.5766} & \textbf{0.8273} & 0.3937 & \underline{0.5106} & 0.7343 & 0.8289 & 0.2299 & 0.0671 & 0.6768 \\
Fixed $a_0=3$ ($7/13/25/49$) & 0.0859 & 1.7006 & \textbf{0.5769} & 0.8264 & \underline{0.3953} & \textbf{0.5118} & \textbf{0.7354} & \textbf{0.8296} & \underline{0.2093} & \textbf{0.0657} & \underline{0.6671} \\
Fixed $a_0=4$ ($9/17/33/65$) & 0.0860 & \textbf{1.6997} & 0.5765 & 0.8265 & \textbf{0.3954} & 0.5105 & 0.7338 & 0.8288 & \textbf{0.2051} & 0.0665 & 0.6891 \\
Adaptive $a_0(N)$ & \textbf{0.0852} & \underline{1.7002} & 0.5763 & \underline{0.8270} & 0.3909 & 0.5088 & 0.7338 & 0.8286 & 0.2107 & 0.0665 & 0.7030 \\
\midrule
\multicolumn{12}{l}{\textbf{Pooled} (357 sequences)} \\
Full attention & 0.1172 & 10.4292 & 0.5569 & 0.8019 & 0.3743 & 0.4794 & 0.6939 & 0.7934 & 2.6720 & 0.5797 & 0.6560 \\
Constant $5/5/5/5$ & \textbf{0.1041} & 2.1224 & 0.5806 & 0.8183 & 0.4245 & 0.5296 & 0.7311 & 0.8182 & 0.4102 & 0.0858 & \textbf{0.5346} \\
Constant $11/11/11/11$ & 0.1046 & 2.1508 & 0.5833 & 0.8201 & 0.4275 & 0.5331 & \underline{0.7346} & 0.8204 & 0.2956 & 0.0746 & 0.5422 \\
Constant $15/15/15/15$ & 0.1052 & 2.1514 & 0.5828 & 0.8203 & 0.4274 & 0.5324 & 0.7343 & \underline{0.8204} & 0.2769 & 0.0732 & 0.5458 \\
Fixed $a_0=1$ ($3/5/9/17$) & \underline{0.1043} & \textbf{2.1199} & 0.5830 & 0.8201 & 0.4258 & 0.5307 & 0.7312 & 0.8174 & 0.3510 & 0.0791 & 0.5597 \\
Fixed $a_0=2$ ($5/9/17/33$) & 0.1046 & \underline{2.1211} & \underline{0.5856} & \textbf{0.8215} & 0.4312 & 0.5350 & 0.7340 & 0.8196 & 0.2746 & 0.0726 & 0.5448 \\
Fixed $a_0=3$ ($7/13/25/49$) & 0.1049 & 2.1351 & \textbf{0.5856} & 0.8212 & \underline{0.4323} & \textbf{0.5362} & \textbf{0.7351} & \textbf{0.8204} & \underline{0.2561} & \underline{0.0714} & \underline{0.5415} \\
Fixed $a_0=4$ ($9/17/33/65$) & 0.1051 & 2.1392 & 0.5850 & \underline{0.8213} & \textbf{0.4326} & \underline{0.5356} & 0.7344 & 0.8201 & \textbf{0.2519} & \textbf{0.0713} & 0.5559 \\
Adaptive $a_0(N)$ & 0.1046 & 2.1332 & 0.5848 & 0.8207 & 0.4292 & 0.5343 & 0.7340 & 0.8190 & 0.2585 & 0.0722 & 0.5599 \\
\bottomrule
\end{tabular}%
}
\end{table}

\begin{table}[!t]
\centering
\caption{\textbf{Attention on unordered SpatialBench views.} ETH3D has $10$--$22$ views per scene and HiRoom has $10$. In Tables~\ref{tab:app_loft_unordered_window} and~\ref{tab:app_loft_stage_attribution}, \textbf{bold} and \underline{underlined} scores rank first and second within each block.}
\label{tab:app_loft_unordered_window}
\small
\setlength{\tabcolsep}{4.4pt}
\renewcommand{\arraystretch}{1.08}
\begin{tabular}{@{}ll*{7}{c}@{}}
\toprule
 & & \multicolumn{2}{c}{\textbf{Depth}} & \multicolumn{2}{c}{\textbf{Camera pose}} & \multicolumn{3}{c}{\textbf{Trajectory}} \\
\cmidrule(lr){3-4}\cmidrule(lr){5-6}\cmidrule(lr){7-9}
Subset & LB1 schedule & AbsRel$\downarrow$ & $\delta_{1.03}\uparrow$ & AUC@3$\uparrow$ & AUC@30$\uparrow$ & ATE$\downarrow$ & RPE$_t$$\downarrow$ & RPE$_r$$\downarrow$ \\
\midrule
\multirow{3}{*}{ETH3D ($8$)} & Fixed $a_0=1$ ($3/5/9/17$) & \textbf{0.0286} & \textbf{0.7116} & 0.2531 & 0.7799 & \underline{0.9006} & \underline{0.4722} & 7.2579 \\
 & Fixed $a_0=3$ ($7/13/25/49$) & 0.0301 & 0.6943 & \textbf{0.2667} & \underline{0.7881} & 1.3380 & 0.7907 & \underline{2.4422} \\
 & Full attention & \underline{0.0293} & \underline{0.7069} & \underline{0.2659} & \textbf{0.7970} & \textbf{0.7147} & \textbf{0.3903} & \textbf{2.2335} \\
\cmidrule(lr){1-9}
\multirow{3}{*}{HiRoom ($6$)} & Fixed $a_0=1$ ($3/5/9/17$) & \textbf{0.0108} & \textbf{0.9490} & 0.8346 & 0.9794 & 0.0171 & 0.0223 & \underline{0.5075} \\
 & Fixed $a_0=3$ ($7/13/25/49$) & 0.0111 & 0.9459 & \textbf{0.8494} & \underline{0.9820} & \underline{0.0154} & \underline{0.0205} & 0.5133 \\
 & Full attention & \underline{0.0110} & \underline{0.9484} & \underline{0.8457} & \textbf{0.9821} & \textbf{0.0146} & \textbf{0.0190} & \textbf{0.5020} \\
\cmidrule(lr){1-9}
\multirow{3}{*}{Combined ($14$)} & Fixed $a_0=1$ ($3/5/9/17$) & \textbf{0.0210} & \textbf{0.8133} & 0.5023 & 0.8654 & \underline{0.5220} & \underline{0.2794} & 4.3649 \\
 & Fixed $a_0=3$ ($7/13/25/49$) & 0.0220 & 0.8021 & \textbf{0.5164} & \underline{0.8712} & 0.7712 & 0.4606 & \underline{1.6156} \\
 & Full attention & \underline{0.0215} & \underline{0.8104} & \underline{0.5144} & \textbf{0.8763} & \textbf{0.4147} & \textbf{0.2312} & \textbf{1.4914} \\
\bottomrule
\end{tabular}
\end{table}

\begin{table}[!t]
\centering
\caption{\textbf{Widening early or late LB1 windows on extended VRBench.} Rounding can make differently ranked values appear equal.}
\label{tab:app_loft_stage_attribution}
\small
\setlength{\tabcolsep}{3.6pt}
\renewcommand{\arraystretch}{1.08}
\begin{tabular}{@{}ll*{7}{c}@{}}
\toprule
 & & \multicolumn{2}{c}{\textbf{Depth}} & \multicolumn{2}{c}{\textbf{Camera pose}} & \multicolumn{3}{c}{\textbf{Trajectory}} \\
\cmidrule(lr){3-4}\cmidrule(lr){5-6}\cmidrule(lr){7-9}
Subset & LB1 widths ($W_1/W_2/W_3/W_4$) & AbsRel$\downarrow$ & $\delta_{1.03}\uparrow$ & AUC@3$\uparrow$ & AUC@30$\uparrow$ & ATE$\downarrow$ & RPE$_t$$\downarrow$ & RPE$_r$$\downarrow$ \\
\midrule
\multirow{4}{*}{All ($186$)} & Fixed $a_0=1$ ($3/5/9/17$) & 0.0777 & 0.5985 & 0.3462 & 0.7762 & 0.9096 & 0.1110 & 0.8022 \\
 & Steps $3$--$4$ wide ($3/5/25/49$) & 0.0776 & 0.6003 & 0.3503 & 0.7808 & 0.8016 & \underline{0.1038} & \underline{0.7572} \\
 & Steps $1$--$3$ wide ($7/13/17/17$) & \underline{0.0770} & \underline{0.6037} & \underline{0.3537} & \underline{0.7850} & \underline{0.7594} & \textbf{0.1035} & \textbf{0.7332} \\
 & Fixed $a_0=3$ ($7/13/25/49$) & \textbf{0.0769} & \textbf{0.6044} & \textbf{0.3560} & \textbf{0.7872} & \textbf{0.6997} & 0.1038 & 0.7646 \\
\cmidrule(lr){1-9}
\multirow{4}{*}{$N\ge 100$ ($117$)} & Fixed $a_0=1$ ($3/5/9/17$) & 0.0628 & 0.6385 & 0.3637 & 0.7936 & 1.4225 & 0.1650 & 0.9348 \\
 & Steps $3$--$4$ wide ($3/5/25/49$) & \underline{0.0619} & 0.6426 & 0.3694 & 0.8014 & 1.2496 & 0.1531 & \underline{0.8817} \\
 & Steps $1$--$3$ wide ($7/13/17/17$) & 0.0620 & \underline{0.6430} & \underline{0.3717} & \underline{0.8062} & \underline{1.1847} & \textbf{0.1529} & \textbf{0.8625} \\
 & Fixed $a_0=3$ ($7/13/25/49$) & \textbf{0.0614} & \textbf{0.6448} & \textbf{0.3755} & \textbf{0.8101} & \textbf{1.0884} & \underline{0.1530} & 0.9058 \\
\bottomrule
\end{tabular}
\end{table}

\begin{itemize}
    \item \textbf{Constant widths and radius doubling.} On SpatialBench Continuous, ClassicBench, VRBench, and Pooled, the best radius-doubling schedule gives lower ATE than any constant-width schedule tested (Table~\ref{tab:app_loft_window_ablation}). Pose AUC depends on the benchmark. For instance, on SpatialBench Continuous a constant width of 11 reaches $0.8376$ AUC@30, compared with $0.8366$ for the best radius-doubling schedule. On VRBench, the corresponding scores are $0.8294$ and $0.8296$.
    \item \begin{samepage}\textbf{Which steps benefit from wider windows?} On the $N\ge100$ subset of extended VRBench (117 recordings, Table~\ref{tab:app_loft_stage_attribution}), widening all four steps from $3/5/9/17$ to $7/13/25/49$ lowers ATE from $1.4225$ to $1.0884$. Widening the first three steps to $7/13/17/17$ gives $1.1847$ ATE, recovering $71.2\%$ of the reduction, while widening only the last two steps to $3/5/25/49$ gives $1.2496$ ($51.8\%$). Widening all four steps gives the largest gain. Since the two schedules that start with $7/13$ differ at both steps 3 and 4, we cannot attribute the remaining gain to step 4 alone.\par
    \end{samepage}
    \item \begin{samepage}\textbf{Unordered views and sparse sampling.} On ETH3D and HiRoom (14 unordered scenes, Table~\ref{tab:app_loft_unordered_window}), full attention reduces mean ATE by $20.6\%$ ($0.5220$ to $0.4147$) and RPE$_r$ by $65.8\%$ ($4.36^\circ$ to $1.49^\circ$) relative to fixed $a_0=1$. For heavily subsampled videos, we also test a gate based on the cosine similarity of adjacent-frame DINOv3 patch tokens. It resets $a_0=2$ to $1$ below $0.842$ similarity and caps $a_0\ge4$ at $3$ below $0.89$. On all 98 stride-2 SpatialBench Continuous clips, the gate gives $0.1664$ ATE, compared with $0.1701$ for fixed $a_0=1$ and $0.2007$ for the length-adaptive rule. On the 81 matched scenes, the respective scores are $0.1994$, $0.2039$, and $0.2409$. On extended VRBench, however, gating raises ATE from $0.6594$ to $0.6993$. We therefore use Eq.~\eqref{eq:adaptive_a0} without gating by default.\par
    \end{samepage}
\end{itemize}

\begingroup
\makeatletter
\setlength{\@fpsep}{\floatsep}
\makeatother
\clearpage
\endgroup
\section{Extended Visualizations}
\label{sec:app_extra_vis}

\begin{figure}[!ht]
    \centering
    \includegraphics[width=1.0\textwidth]{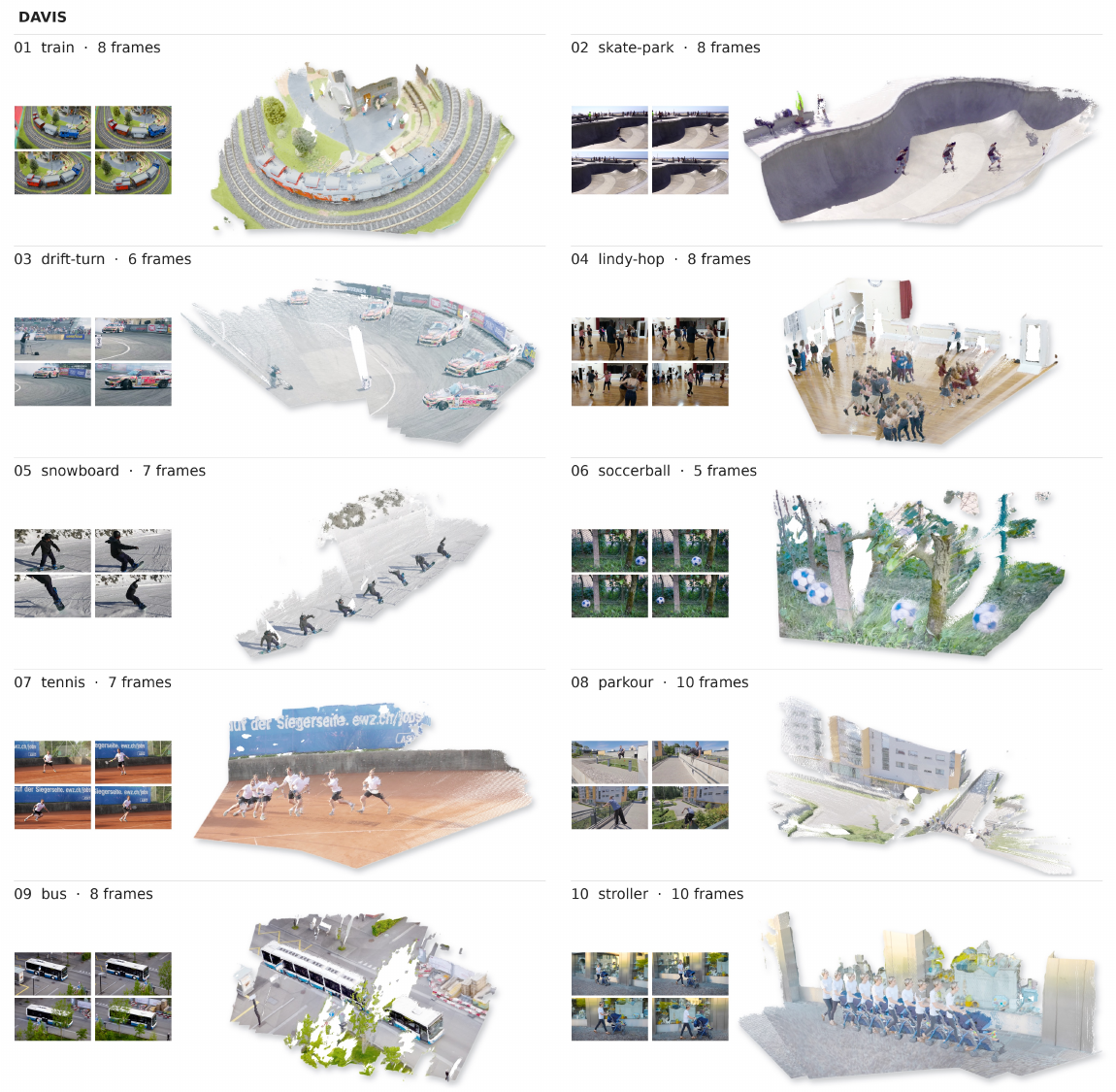}
    \caption{LoFT reconstructions of dynamic scenes from DAVIS~\cite{davis_2017}.}
    \label{fig:davis_vis_pointcloud}
\end{figure}

\begin{figure}[!t]
    \centering
    \includegraphics[width=1.0\textwidth]{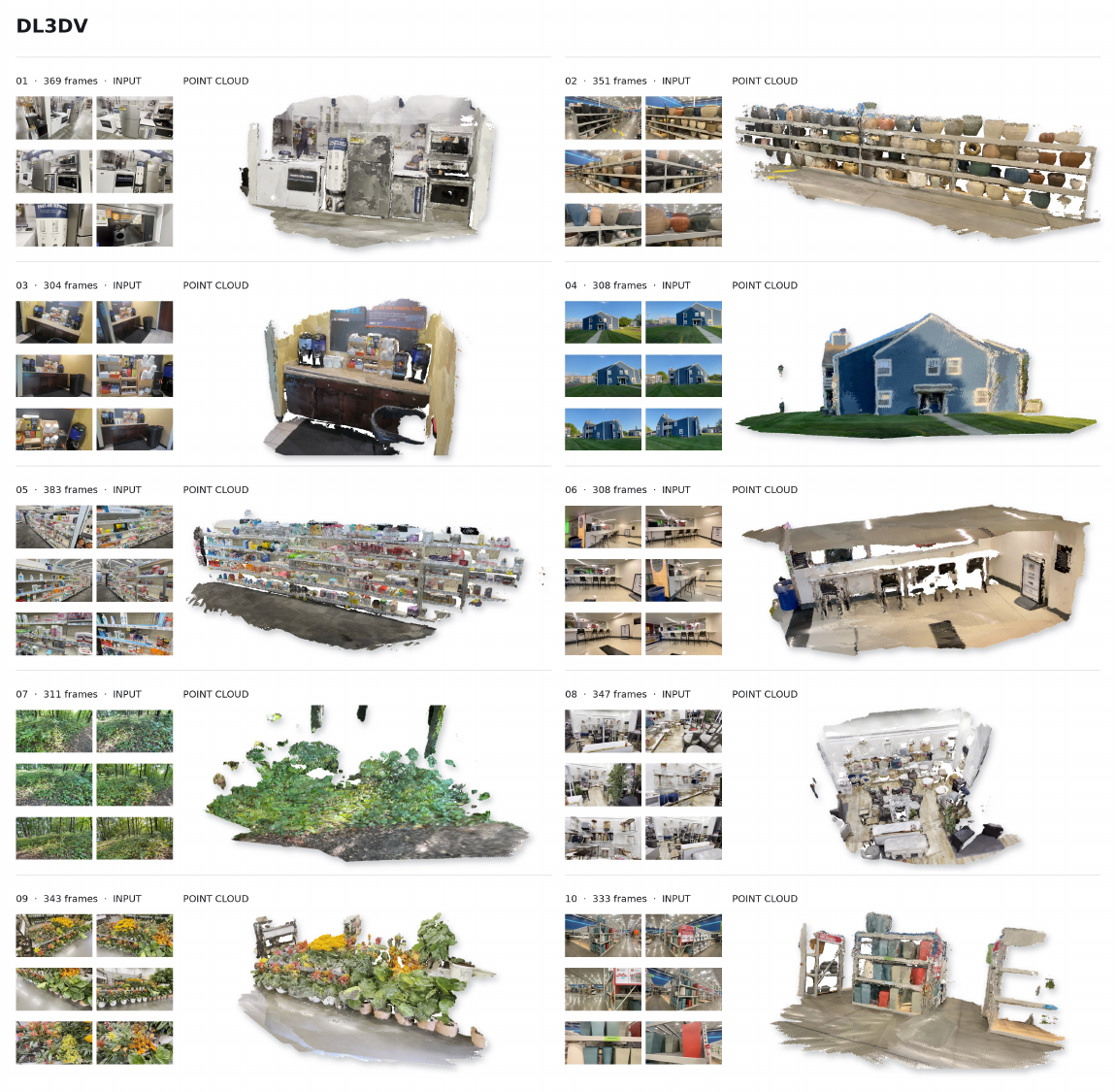}
    \caption{LoFT reconstructions of indoor and outdoor scenes from DL3DV~\cite{ling2024dl3dv}.}
    \label{fig:dl3dv_vis_pointcloud}
\end{figure}

\begin{figure}[!t]
    \centering
    \includegraphics[width=1.0\textwidth]{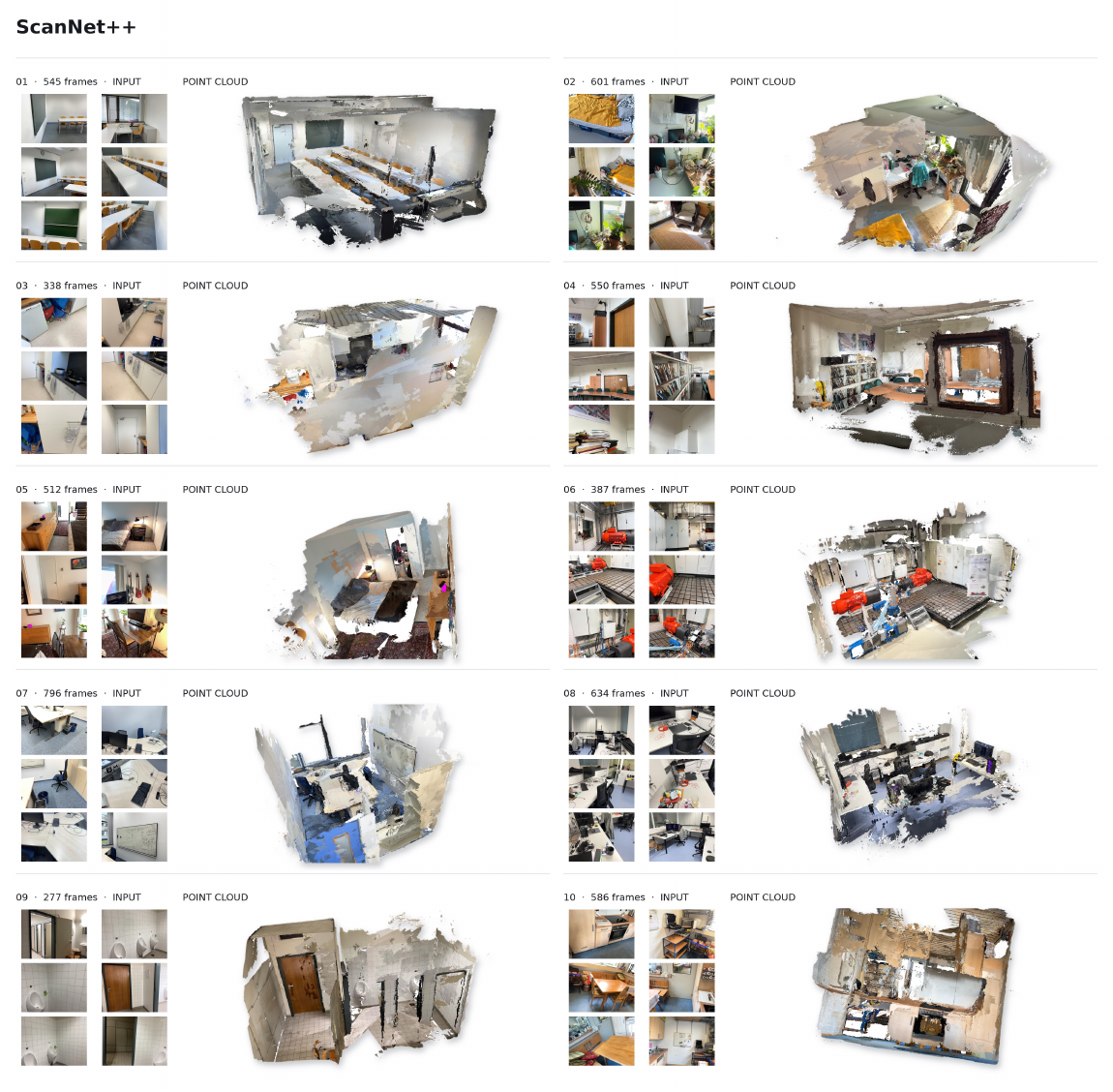}
    \caption{LoFT reconstructions on ScanNet++~\cite{yeshwanth2023scannet++}. Some inputs skip a middle segment of the video.}
    \label{fig:scannetpp_vis_pointcloud}
\end{figure}

\begin{figure}[!t]
    \centering
    \includegraphics[width=1.0\textwidth]{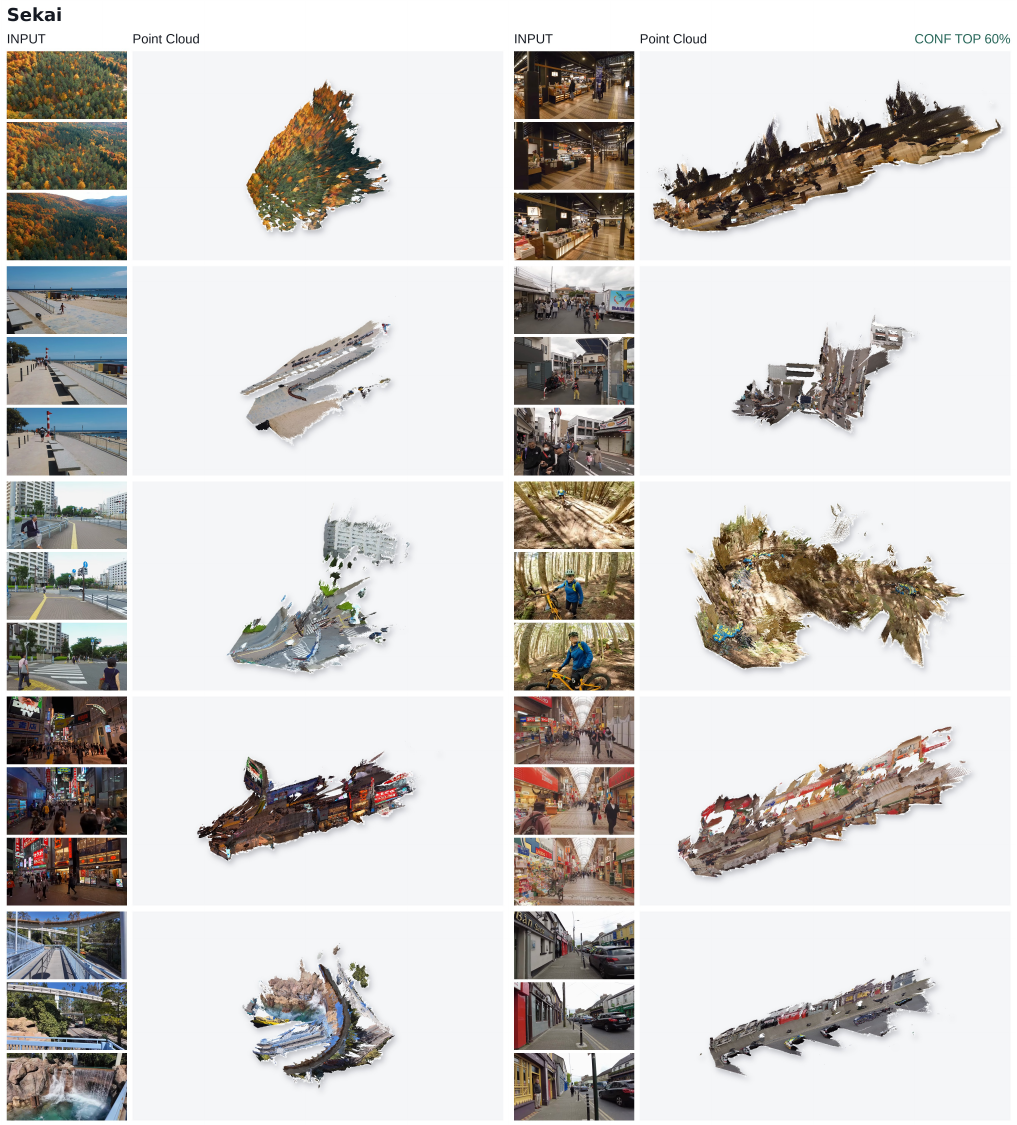}
    \caption{LoFT reconstructions of 900-frame videos from Sekai~\cite{li2025sekai} and Sekai2~\cite{he2026sekai2}.}
    \label{fig:sekai_vis_pointcloud1}
\end{figure}

\begin{figure}[!t]
    \centering
    \includegraphics[width=1.0\textwidth]{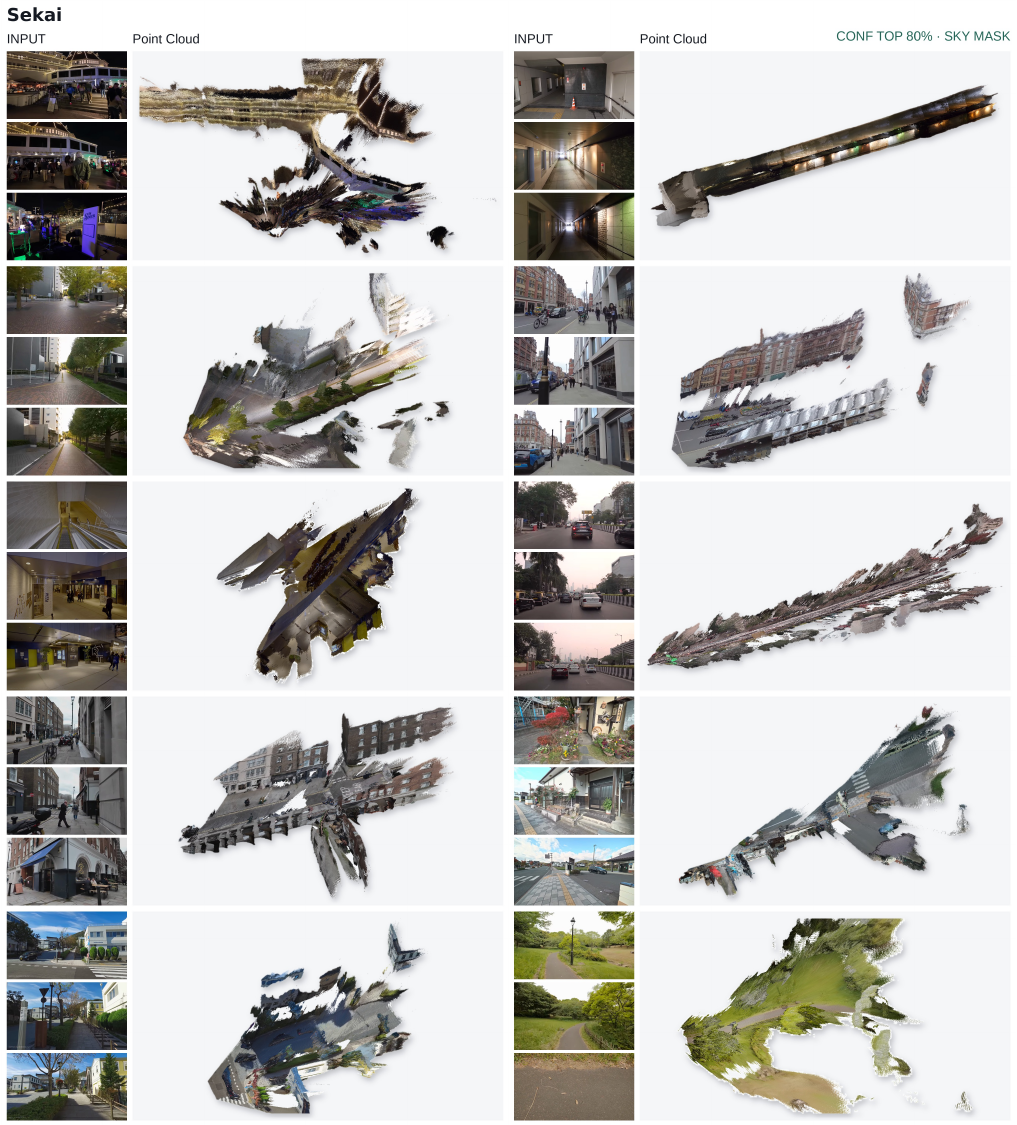}
    \caption{Additional 900-frame reconstructions from Sekai~\cite{li2025sekai} and Sekai2~\cite{he2026sekai2}.}
    \label{fig:sekai_vis_pointcloud2}
\end{figure}

Figures~\ref{fig:davis_vis_pointcloud}--\ref{fig:sekai_vis_pointcloud2} show additional reconstructions. For the long videos in Figs.~\ref{fig:sekai_vis_pointcloud1} and~\ref{fig:sekai_vis_pointcloud2}, LoFT processes all 900 frames (30 seconds at 30\,FPS) in one forward pass.

\end{document}